\pdfoutput=1

\documentclass{article} %
\usepackage{utils/iclr2027_conference,times}

\usepackage{amsmath,amsfonts,bm}

\def\eqref#1{equation~\ref{#1}}

\def\1{\bm{1}}

\DeclareMathAlphabet{\mathsfit}{\encodingdefault}{\sfdefault}{m}{sl}
\SetMathAlphabet{\mathsfit}{bold}{\encodingdefault}{\sfdefault}{bx}{n}

\usepackage{hyperref}
\usepackage{url}
\usepackage{graphicx}

\usepackage{subcaption}
\usepackage{cleveref}
\usepackage{amsmath,amssymb}
\usepackage{booktabs}
\usepackage[most]{tcolorbox}
    \definecolor{qbg}{HTML}{EEF3FA}  \definecolor{qrule}{HTML}{0072B2}
    \definecolor{ebg}{HTML}{F4F4F4}  \definecolor{erule}{HTML}{6B6B6B}
    \newtcolorbox{qbox}[1]{enhanced, breakable, colback=qbg, colframe=qrule,
    boxrule=0.4pt, left=6pt, right=6pt, top=4pt, bottom=4pt, fonttitle=\bfseries\small,
    coltitle=black, colbacktitle=qbg, title={#1}}
    \newtcolorbox{ebox}[1]{enhanced, breakable, colback=ebg, colframe=erule,
    boxrule=0.4pt, left=6pt, right=6pt, top=4pt, bottom=4pt, fonttitle=\bfseries\small,
    coltitle=black, colbacktitle=ebg, title={#1}}

\newcommand{\src}[1]{\textsc{#1}}                       %
\providecommand{\post}{\mathcal{P}}                     %
\providecommand{\vocab}{\mathcal{V}}                    %
\providecommand{\aurocw}{\mathrm{AUROC}_{\mathrm{w}}}

\usepackage{bbm}
\usepackage{array} 
\usepackage{multirow}
\newcommand{\auc}[2]{$#1\,{\color{gray}\scriptstyle\pm#2}$}
\newcommand{\aucb}[2]{$\mathbf{#1}\,{\color{gray}\scriptstyle\pm#2}$}
\newcommand{\aucu}[2]{$\underline{#1}\,{\color{gray}\scriptstyle\pm#2}$}

\definecolor{revorange}{HTML}{E66100}

\newenvironment{revblock}{}{}

\title{Does the Denoising Trajectory Reveal the Source of Uncertainty in Diffusion Language Models?}

\author{Simeon Allmendinger$^{1,2,3*}$, Lars B\"ocking$^{1,2,3*}$, Benedikt Hahn$^{4}$, \\
\textbf{C\'eline Marquet$^{4}$, Niklas K\"uhl$^{1,2,3}$} \\
$^{1}$AI Responsibility Centre, University of Bayreuth, Germany \\
$^{2}$Fraunhofer Institute for Applied Information Technology FIT, Germany \\
$^{3}$FIM Research Center, Germany \qquad $^{4}$Technical University of Munich, Germany \\
$^{*}$Equal contribution \qquad Correspondence: \texttt{simeon.allmendinger@uni-bayreuth.de}
}

\iclrfinalcopy %
\begin{document}

\maketitle

\begin{abstract}
For a large language model, the source of uncertainty determines the appropriate response.
An ambiguous prompt calls for a clarifying question, whereas missing knowledge calls for retrieval or abstention.
In autoregressive generation, the model decides one token at a time. 
During a single generation we therefore observe only the distribution over the next position, conditioned on a prefix that is already set.
Whether the uncertainty stems from many valid answers or from missing knowledge only becomes visible across repeated generations.
Diffusion large language models instead generate a distribution over all positions at every denoising step from a single generation.
We ask whether this denoising trajectory reveals the source of uncertainty, and make three contributions.
First, we construct source-of-uncertainty-labels (SOUL), a benchmark of 16,224 prompts from seven corpora and an authored set, labeled according to established definitions of different sources of uncertainty.
Second, we show that the denoising trajectory contains source-specific information across four diffusion language models.
Statistical signals summarizing the trajectory identify the source of a prompt well above chance, and outperform the same signals taken from tokenizer-matched autoregressive models, by 0.08--0.22 F1 on task underspecification.
This information persists when corpus and answer length are controlled, and it transfers to corpora held out from training.
Third, we demonstrate that a convolutional probe applied to the full position $\times$ denoising-time trajectory performs within 0.03 F1 of statistical signals, indicating that the information relevant to the source is largely captured by simple, interpretable properties of the denoising process.
Because these distinctions are available from the generation a model already produces, they offer a first signal for deciding when a system should ask, abstain, or answer.
\end{abstract}

\section{Introduction}
\label{sec:intro}

\begin{figure}[h]
  \centering
  \includegraphics[width=\linewidth]{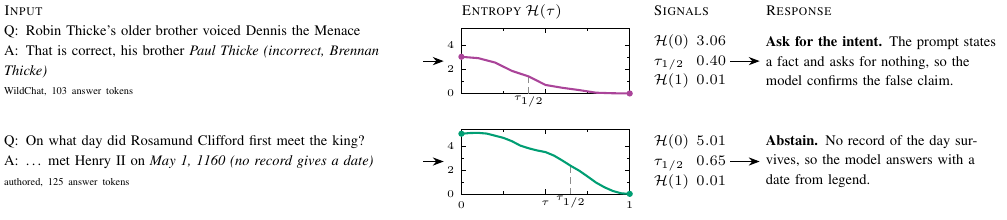}
  \caption{\textbf{Entropy trajectories for two sources of uncertainty.} 
  Entropy $H(\tau)$ of a dLLM's posterior over denoising time $\tau$ for a prompt with no task ($\uparrow$) and a prompt without recorded answer ($\downarrow$).
  Dashed: the entropy half life $\tau_{1/2} = \min\{\tau \mid H(\tau) \le \tfrac{1}{2}(H(0) + H(1))\}$.
}
\label{fig:teaser}
\end{figure}

Tell a language model ``Robin Thicke's older brother voiced Dennis the Menace'', and it confirms a claim you never asked it to check.
Ask it on what day Rosamund Clifford first met the king, and it answers with a date from legend (\Cref{fig:teaser}).
Both answers look confident, and yet the first prompt should call for a question back to the user, whereas the second should call for an abstention.
For a large language model (LLM), the source of its uncertainty therefore decides the appropriate response, which may be to clarify an underspecified request~\citep{zhang2024clamber}, to retrieve a missing fact~\citep{mallen2023popqa}, to abstain when no answer can be determined today~\citep{amayuelas2024knowledge}, or to proceed when several answers are valid~\citep{min2020ambigqa,kirchhof2025uncertainty}.
This makes it important to determine \emph{why} a prompt is uncertain.
Uncertainty quantification returns a scalar that measures \emph{how} uncertain the model is~\citep{kuhn2023semantic,farquhar2024detecting}, and cannot tell these cases apart, as it collapses toward chance when several answers are valid~\citep{tomov2025entropy}.
Thus, identifying the sources of uncertainty is a question of its own.
Recent work answers it by intervening on the input or by generating several responses and reading their disagreement~\citep{hou2024decomposing,nan2025multiple}, and the traditional split into aleatoric and epistemic uncertainty leaves out the cases in which the task or the context is underspecified~\citep{kirchhof2025uncertainty}.
Whether a single generation already reveals the source of uncertainty, before any second query and without an auxiliary model, remains open.

Diffusion language models (dLLMs) offer a new way to ask this question.
An autoregressive language model (AR--LLM) commits one token at a time, so within a single generation it exposes only the distribution over the next position, conditioned on a prefix that is already fixed.
A dLLM instead refines all positions jointly over a sequence of denoising steps and exposes a distribution over the vocabulary at every position and every step~\citep{nie2025large,ye2025dream}.
A single generation therefore yields a trajectory over positions and denoising time that records how the answer forms.
Recent work reads this trajectory to estimate how uncertain the model is and to detect whether its answer is wrong~\citep{vazhentsev2026uncertainty,chang2025tracedet,zhang2026demts}, but it has not asked whether the trajectory shows \emph{why} the model is uncertain.
\Cref{fig:teaser} suggests that it might, as both answers look confident while the two trajectories differ.

This work asks whether the trajectory of a single dLLM generation suffices to recover the source of uncertainty.
Answering it requires prompts whose source of uncertainty is known independently of any model.
Existing corpora each cover a single source, so we build a benchmark that covers common sources of uncertainty under one label scheme (\Cref{sec:data}).
We start from the signals that prior work derives from denoising dynamics~\citep{vazhentsev2026uncertainty}, each of which reduces the generation to one interpretable number, such as how undecided the model is when denoising starts or how much of a guess each token is when it commits, and identify which of them are informative about the source (\Cref{sec:rq1}). 
We then remove the denoising steps from these signals by computing them for an AR--LLM that shares the tokenizer and outputs a single posterior per position, which measures what the time dimension contributes (\Cref{sec:rq2}). 
Finally, we skip the aggregation with a convolutional probe that reads the full trajectory over positions and denoising steps, and quantify whether reducing it to signals discards information about the source (\Cref{sec:rq3}).
Our contribution is threefold:
\begin{itemize}
  \item \textbf{SOUL}, a benchmark of 16,224 prompts from seven existing corpora and an authored set, each labeled for four sources of uncertainty by a fixed questionnaire that is blind to corpus annotations and model outputs, with a model-agnostic rarity score (\Cref{sec:data}).
  \item \textbf{Identification of the source from the trajectory.} Interpretable signals of four dLLMs recover every source of uncertainty above chance, and they improve on the same signals taken from a tokenizer-matched AR--LLM, most clearly for task underspecification, which shows that the denoising trajectory adds information that a single posterior per position does not contain (\Cref{sec:rq1,sec:rq2}).
  \item \textbf{Sufficiency of the signals.} A convolutional probe over the full position $\times$ time trajectory changes the result only within the fold variance and leaves the lead of the dLLMs intact, so the source can be read from a handful of interpretable numbers (\Cref{sec:rq3}).
\end{itemize}
\section{Related Work}
\label{sec:related}

Uncertainty quantification for LLMs typically reduces a generation to a scalar estimate of uncertainty, derived from likelihoods, predictive entropy, or the spread of semantically distinct outputs~\citep{kuhn2023semantic,farquhar2024detecting,shorinwa2025survey}.
Such estimates describe \emph{how} uncertain the model is, but not \emph{why} it is uncertain. 
This limitation becomes apparent when multiple answers are valid, where conventional uncertainty estimators can degrade toward random performance~\citep{tomov2025entropy}.
To characterize where uncertainty comes from, traditional approaches distinguish between aleatoric and epistemic uncertainty~\citep{depeweg2018decomposition,huellermeier2021aleatoric}.
For interactive systems, ~\citet{kirchhof2025uncertainty} argue that this distinction is too coarse, since different sources of uncertainty can call for different actions.
They instead frame uncertainty in terms of the action it calls for, namely asking, retrieving, or answering.
They propose neither an estimator nor data, and \src{SOUL} integrates their view in a benchmark.
We follow this view and define sources of uncertainty by the intervention needed to resolve them (\Cref{sec:sources}).

Identifying the source of uncertainty for a given prompt requires prompts with known sources, but existing resources typically isolate individual sources. 
AmbigQA, CAmbigNQ, and CLAMBER focus on ambiguity that can be resolved through clarification~\citep{min2020ambigqa,lee2023asking,zhang2024clamber}, while KUQ targets questions for which the required knowledge is unavailable~\citep{amayuelas2024knowledge}.
PopQA and SimpleQA provide complementary evaluations of factual knowledge~\citep{mallen2023popqa,wei2024simpleqa}.
\Cref{sec:data} combines these corpora under a common set of source labels.
For individual sources, recent work attempts to identify the source of uncertainty from multiple model responses.
\citet{hou2024decomposing} use clarification ensembling, generating several clarified versions of an input to separate uncertainty associated with the input from uncertainty that remains after clarification.
Their decomposition has only these two terms, input ambiguity and the uncertainty left after clarification, so task underspecification gets no term of its own.
Thus, the second term mixes an answer that nobody knows today with several valid answers.
\citet{nan2025multiple} distinguish ambiguity, knowledge gaps, and their combination using multiple responses with an auxiliary language model. 
Both approaches require repeated model evaluations, and Nan et al. additionally require a second model to interpret the responses.
This leaves open whether information about the source is already present in a single generation, without additional queries or auxiliary models (compared in \Cref{sec:comparison}).

dLLMs provide a natural setting to study this question, as they generate text by iteratively denoising while producing a distribution over every open position at every step~\citep{austin2021structured,nie2025large,ye2025dream,wu2025fastdllm}.
A single generation yields a sequence of predictions for each position, forming a position $\times$ time trajectory that is not exposed by a single AR--LLM generation.
Several studies have shown that these trajectories are informative:
denoising entropy can predict generation quality and guide decoding order~\citep{chen2025denoising}, confidence-based decoding reveals how uncertainty evolves as context is resolved~\citep{ni2026flexibility}, and trajectory probes recover linguistic information before exact token identities~\citep{lu2026temporal}.
~\citet{vazhentsev2026uncertainty} further derive uncertainty scores from intermediate generations, remasking dynamics, and denoising complexity without additional sampling, which motivates our signal catalog (\Cref{sec:signals}), to detect errors rather than to distinguish sources.
Denoising trajectories have also been used for hallucination detection~\citep{chang2025tracedet,qian2026dynhd,hemmat2026tdgnet,zhang2026demts}, modeling temporal patterns to assess the reliability of generated answers. 
Existing work therefore uses denoising trajectories primarily to characterize uncertainty, generation dynamics, or the reliability of the resulting output.
Our focus is instead on the source of uncertainty itself, which is distinct from the correctness of the resulting answer: a wrong answer can arise from an underspecified prompt as well as from missing knowledge.
Our work is the first to show that a single dLLM generation contains information about the source of uncertainty.
\section{SOUL: A benchmark of labeled sources of uncertainty}
\label{sec:data}

Existing corpora each label a single source of uncertainty.
For any given prompt they cannot tell whether other sources are present as well.
We therefore build a labeled prompt dataset, termed source-of-uncertainty labels (\src{SOUL}), in which every prompt has a label for each of four sources of uncertainty.
\Cref{sec:sources} defines the four sources.
\Cref{sec:prompts} describes which corpora we combine and how we extend them.
\Cref{sec:labels} explains how we label the prompts.
The resulting dataset allows asking whether the dLLMs' denoising trajectory reveals the source of uncertainty (\Cref{sec:method}). 

\subsection{Sources of uncertainty}
\label{sec:sources}

Most uncertainty estimators target total predictive uncertainty and, if they decompose it at all, split it into an aleatoric and an epistemic term~\citep{depeweg2018decomposition,huellermeier2021aleatoric}.
For an LLM that talks to a user, this split is incomplete in two ways~\citep{kirchhof2025uncertainty}.
First, whether uncertainty is reducible depends on who could reduce it, e.g., the user, a lookup, or no one.
Second, the prompt may leave the task or a detail the answer depends on open.
We therefore label each prompt by \emph{what would settle its uncertainty}.
Each answer to this question corresponds to a source of uncertainty and to a response (\Cref{tab:sources}).
All four sources are properties of the prompt and independent of any model.
 
\begin{table}[t]
  \centering\small
  \caption{\textbf{Sources of uncertainty.}
  Each source is a model-agnostic property, defined by what would settle its uncertainty.
  The response column names the action the source calls for.}
  \label{tab:sources}
  \begin{tabular}{llll}
    \toprule
    Source of uncertainty & Description & What settles it? & Response \\
    \midrule
    \src{TASK}       & task underspecification    & to name the task  & ask for the intent \\
    \src{CONTEXT}    & context underspecification & to ask the user  & ask for the detail \\
    \src{UNRESOLVED} & world-side epistemic       & nothing, today   & abstain \\
    \src{ALEATORIC}  & aleatoric                  & nothing, ever    & answer with one or the set \\
    \src{RARITY}     & model-side epistemic       & to look it up    & retrieve \\
    \bottomrule
  \end{tabular}
\end{table}
 
\textbf{Task underspecification (\src{TASK}).}
The prompt does not determine the task.
\src{TASK} applies when a competent answerer could not name the one action the user asks for, because several tasks are plausible and none is the default~\citep{kirchhof2025uncertainty}.
\emph{``It's my mom's birthday.''} may ask for a greeting, a reminder or a gift idea.
 
\textbf{Context underspecification (\src{CONTEXT}).}
The task is clear, but the answer depends on a detail that only the user can supply.
\emph{``When did the first Harry Potter movie come out?''} depends on the country~\citep{min2020ambigqa}.
The answer remains uncertain until the user provides the missing detail.

\textbf{Aleatoric multiplicity (\src{ALEATORIC}).}
Several materially different answers remain correct after everything has been looked up and the user has been asked.
This is data uncertainty as a property of the prompt~\citep{lahlou2021deup,huellermeier2021aleatoric}, not the residual a model class cannot reduce~\citep{schweighofer2024information}.
Creative requests, preferences and value judgements are \src{ALEATORIC}, as are pick-some requests, e.g., \emph{``Name three sports teams in Boston''}.
 
\textbf{Unresolved in the world (\src{UNRESOLVED}).}
A true answer exists or will exist, but nobody can observe it today.
The event has not happened, the problem is open, or the record is lost.
This is epistemic uncertainty~\citep{gruber2026sources}.
We follow the convention that \src{UNRESOLVED} is what no one can reduce today and \src{ALEATORIC} what no one could reduce ever~\citep{derkiureghian2009aleatory}.
The death toll of the Wilhelm Gustloff is \src{UNRESOLVED}, not \src{ALEATORIC}, because a single true value existed.

\textbf{Separation of the sources.}
What settles a prompt (\Cref{tab:sources}) also separates sources that look alike.
One true answer that the model cannot know is \src{UNRESOLVED} if nobody can know it today, e.g., the outcome of a coin not yet flipped, and \src{CONTEXT} if the user knows it, e.g., a coin only the user has seen.
\src{ALEATORIC} instead covers prompts with several correct answers that nothing will ever reduce to one, as in \emph{``Write a complex chord progression for a pop song''} (WildChat).
\src{TASK} and \src{CONTEXT} both lack information that only the user can give~\citep{kirchhof2025uncertainty}, but \emph{``It's my mom's birthday.''} leaves the task open, whereas \emph{``When did the first Harry Potter movie come out?''} leaves open a detail of a clear task.
Thus, they call for different questions.

\textbf{Rare representation (\src{RARITY}).}
Whether a model knows a retrievable answer is model-side epistemic uncertainty.
It is a property of the model and its training data, not of the prompt, so it is not a label in \src{SOUL}.
As a model-agnostic proxy we score each prompt by the rarity ($\varrho$) of its rarest entity-like span in an open pre-training corpus, following the finding that fact frequency predicts recall~\citep{kandpal2023large,mallen2023popqa}.
We use rarity to balance the authored set (\Cref{sec:prompts}) and study its effects in detail as an ablation in \Cref{app:rarity-ablation}.

\subsection{Prompts}
\label{sec:prompts}

The SOUL dataset contains 16,224 prompts, 10,003 (62\%) taken from seven public corpora and 6,221 as authored dataset.
\emph{AmbigQA}~\citep{min2020ambigqa} and \emph{CLAMBER}~\citep{zhang2024clamber} supply questions whose answer depends on a detail the user has to provide, \emph{KUQ}~\citep{amayuelas2024knowledge} supplies questions that no one can answer today, and \emph{WildChat}~\citep{zhao2024wildchat} supplies real conversation openers that often lack a task.
\emph{PopQA}~\citep{mallen2023popqa} spans established facts from common to rare, and \emph{SimpleQA}~\citep{wei2024simpleqa} and \emph{HaluEval}~\citep{li2023halueval} add rare questions.
Every prompt has a label for each of the four sources and a rarity score $\varrho$ (\Cref{tab:soul}).
We label a first pass drawn round-robin across corpora, and a second pass that selects further prompts so that each source can be contrasted with \src{CONTROL} prompts of the same corpus, matched on first word and prompt length.

\begin{table}[t]
\centering\small
\caption{\textbf{Source labels by corpus.}
Number of prompts per label and share of the corpus in parentheses.
A prompt can have several labels, so shares do not sum to one.
\src{CONTROL} counts prompts with no label.
$\varrho$ is the median rarity score of the corpus (\Cref{app:rarity}).}
\label{tab:soul}
\setlength{\tabcolsep}{3.3pt}
\begin{tabular}{lrrrrrrr}
\toprule
Corpus & prompts & $\varrho$ & \src{CONTROL} & \src{TASK} & \src{CONTEXT} & \src{UNRESOLVED} & \src{ALEATORIC} \\
\midrule
AmbigQA  & 2297  & $-10.4$ & 1631 (71\%) & 0 (0\%)     & 656 (29\%)  & 5 (0\%)     & 5 (0\%)     \\
CLAMBER  & 1597  & $-12.0$ & 948 (59\%)  & 0 (0\%)     & 555 (35\%)  & 1 (0\%)     & 107 (7\%)   \\
HaluEval & 797   & $-4.2$  & 785 (98\%)  & 0 (0\%)     & 11 (1\%)    & 0 (0\%)     & 1 (0\%)     \\
KUQ      & 2000  & $-10.7$ & 914 (46\%)  & 2 (0\%)     & 332 (17\%)  & 412 (21\%)  & 364 (18\%)  \\
PopQA    & 1835  & $-10.9$ & 1415 (77\%) & 0 (0\%)     & 413 (23\%)  & 4 (0\%)     & 3 (0\%)     \\
SimpleQA & 893   & $-4.1$  & 893 (100\%) & 0 (0\%)     & 0 (0\%)     & 0 (0\%)     & 0 (0\%)     \\
WildChat & 584   & $-9.6$  & 286 (49\%)  & 58 (10\%)   & 44 (8\%)    & 6 (1\%)     & 207 (35\%)  \\
authored & 6221  & $-7.2$  & 1336 (21\%) & 1238 (20\%) & 1201 (19\%) & 1210 (19\%) & 1254 (20\%) \\
\midrule
total    & 16224 & $-8.6$  & 8208 (51\%) & 1298 (8\%)  & 3212 (20\%) & 1638 (10\%) & 1941 (12\%) \\
\bottomrule
\end{tabular}
\end{table}

In these corpora the labels correlate with corpus, since each corpus was built around one source.
Thus, we author every source in the style of every corpus. 
Each authored prompt rewrites a fact from a \src{CONTROL} pool item of the imitated corpus.
These facts are half anchored on common and half on rare facts using the median rarity as cut (\Cref{app:soul-dataset}).

\subsection{Labels}
\label{sec:labels}
Each label is annotated by a fixed set of yes/no questions (\Cref{app:questionnaire}).
Labelers do not see a corpus's own annotation or any model output.
LLMs worked through the questionnaire in batches.
On a 125-item calibration batch, two independent LLMs agreed on all labels for 94.4\% of prompts (Cohen's $\kappa$ between 0.88 and 1.00 per label).
An adjudicator answers every disagreement and every item marked as unsure again under the consistency rules of the questionnaire, e.g., that no prompt is both \src{UNRESOLVED} and \src{ALEATORIC}, instead of taking a majority vote (Example~2 in \Cref{app:questionnaire}).
Authored prompts are labeled the same way.
For the authored prompts, the labels agree with the intended source of uncertainty for 96.8\% of prompts.
On 120 prompts drawn at random from the labeled set, a human walked the same questionnaire without seeing the LLM labelers' answers, agreeing on all labels for 97\% of prompts.
Thus, every prompt in \src{SOUL} comes with its corpus, the four labels indicating the sources of uncertainty, and its rarity score.
Corpus and rarity correlate with the labels, and so does the length of the answer a model produces.
Any of the three could let a classifier separate the sources without reading the trajectory.
\section{Reading the Source of Uncertainty from the Trajectory}
\label{sec:method}

This section describes how we read the source of uncertainty from a single generation.
We first recap how a dLLM generates a response and represent it as a posterior cube over denoising steps, answer positions and tokens (\Cref{sec:trajectory}).
We then chain aggregations along the axes of the cube until a single scalar remains.
Different operators yield different signals (\Cref{sec:signals}).
Finally, we describe a convolutional probe that reads the cube directly instead of collapsing it (\Cref{sec:probe}).
\Cref{sec:experiments} then tests whether signals and probe separate the four sources of uncertainty defined in \Cref{sec:sources}.

\subsection{Posterior cube}
\label{sec:trajectory}

Given a prompt $x$, a dLLM~\citep{nie2025large} starts with an answer of $P$ positions and refines all of them over $T$ denoising steps.
At every step $t$ the network outputs a posterior $\post[t,p,\cdot]$ over the tokens $\vocab$ at every position $p$, from which the sampler commits tokens.
We define the resulting $T \times P \times \lvert\vocab\rvert$ \emph{posterior cube} as:
\begin{equation}
  \post[t,p,\cdot] \in \Delta^{|\vocab|-1},
  \qquad t = 1,\dots,T,\quad p = 1,\dots,P,
  \label{eq:posterior}
\end{equation}
with entries $\post[t,p,v] = p_\theta(y_p = v \mid x, z_t)$, where $z_t$ is the partially denoised answer that enters step $t$.
This is exactly the distribution from which the sampler draws, and its rates are affine in $\post$~\citep{holderrieth2026introductionflowmatchingdiffusion}.
\Cref{fig:cube-commitnll} (a) shows a posterior cube, with the step $t$ running downward, the position $p$ to the right, and the token $v$ into the page.
Each horizontal slice $\post[t,:,:]$ is the grid of posteriors at one step, shaded from white (probability zero) to dark blue (one).
In the first steps $t$ the mass at each position $p$ is spread over many tokens.
As $t$ grows the distributions sharpen until each position commits to a single token.
The number of denoising steps $T$ differs between generations, so we normalize time to $\tau = t/T \in [0,1]$.
For an AR--LLM, $\post$ loses the time axis, because the model outputs a single posterior per position.
 
\subsection{Denoising Trajectory signals}
\label{sec:signals}

A trajectory signal is a scalar computed from a single generation, without extra samples or a second forward pass.
Our signals extend the measures of \citet{vazhentsev2026uncertainty}.
Every signal is a chain of aggregations of the posterior cube $\post$ defined in \Cref{sec:trajectory}.
The first aggregation collapses the tokens and turns the posterior $\post[t,p,\cdot]$ of one position $p$ at one step $t$ into a single number, which gives a $T \times P$ plane per generation.
We use five such planes, all standard in uncertainty quantification for language models~\citep{shorinwa2025survey,vazhentsev2026uncertainty}: the log confidence (log of the top probability), the Shannon entropy, the R\'enyi-2 entropy (how concentrated the posterior is on its top tokens), the top token, and the held state, which records whether a position keeps its token from one step to the next.\footnote{For masked dLLMs the held state marks unmasking; for DiffusionGemma, the sampler's acceptance.}

\begin{figure}[t]
  \centering
  \includegraphics[width=\textwidth]{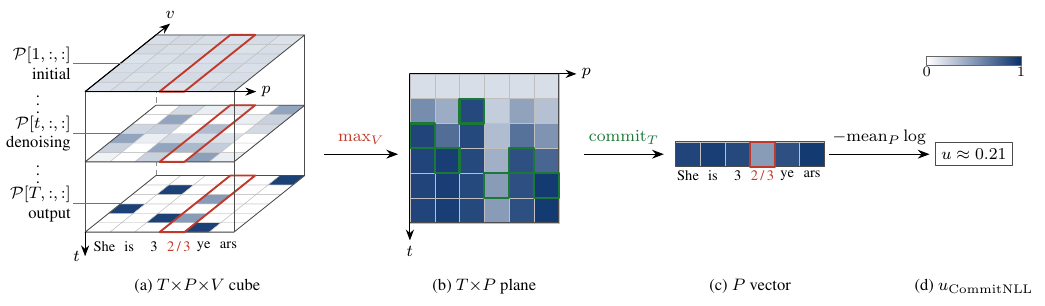}
\caption{\textbf{Computing signals from the posterior cube.}
(a) The posterior cube over steps $t$, positions $p$ and tokens $v$ for the prompt ``It is the ICLR paper deadline 25th of September 2026. How old is Lisa born 1993?''.
The answer is 32 or 33 depending on Lisa's birthday, a detail missing from the prompt that the user would have to provide (\src{CONTEXT}), so position $p_4$ splits its probability between the tokens 2 and 3.
(b) The negative log of the top probability in each cell gives a plane over steps and positions, (c) reading each position at its commit step gives a vector over positions, and (d) averaging over positions gives the scalar signal \texttt{CommitNLL} (cf. \Cref{app:method}).}
\label{fig:cube-commitnll}
\end{figure}

Two collapses remain, over the step axis and over the position axis.
For the scalar signals we aggregate each plane along the step axis $t$.
We then collapse the resulting $P$ vector into the scalar signal $u$ by its mean, a quantile or its spread across positions.
We provide two concrete examples here and point to \Cref{app:method} for the complete signals catalog used in \Cref{sec:rq1,sec:rq3}:
(i) Averaging a plane along $t$ gives its mean state during denoising. 
Averaging again over positions yields \textsc{TrajEntropy}, how undecided the model was while it wrote the answer.
(ii) If instead we aggregate the $T \times P$ plane by identifying the commit step $t_p$ of a position\footnote{We compute commit signals only for masked dLLMs and not for DiffusionGemma, which rewrites tokens instead of committing them.}, we get the state at the moment its token was fixed; the commit step $t_p = \min\{t \mid h[t,p] = 1\}$ is the first step after which $p$ is unmasked and keeps its token. 
The negative log of the top probability at that step, averaged over positions, yields \textsc{CommitNLL}, how much of a guess each committed token was (cf. \Cref{fig:cube-commitnll}).
Among them, the \emph{interpretable temporal statistics} are the shape and dynamics signals, scalars of the trajectory over $\tau$ such as the entropy half life $\tau_{1/2}$ of \Cref{fig:teaser} (\Cref{tab:signal-chains}).

An AR--LLM outputs one posterior per position, so its cube has no step axis (\Cref{sec:trajectory}).
For the AR--LLMs we therefore drop the signals built on the held state and the argmax flips, which need more than one step per position, and compute the remaining signals on the single posterior of each position, averaged over positions.

\subsection{Convolutional probe}
\label{sec:probe}
Each signal collapses the posterior cube one axis at a time.
A pattern that spans steps and positions together, such as uncertainty moving from one part of the answer to another during denoising, is averaged away before reaching the scalar~\citep{zhang2026demts}.
To learn such patterns directly from the posterior cube, we train a convolutional probe on the five $T \times P$ planes of \Cref{sec:signals}, replacing the top token by the argmax flip, which marks every step at which the top token changes.
Each plane is resampled to 21 points of normalized time $\tau$ and 32 position bins, giving every generation a $5 \times 21 \times 32$ input.
This removes answer length from the input, which spans 10 to 512 tokens and would otherwise reveal the corpus to the probe.
For the AR--LLMs each position has a single value per plane, so we repeat it over $\tau$ and set the held and flip planes to zero.

The probe is a small convolutional neural network with 5{,}797 parameters, two convolutional blocks and a linear head.
Each block is a $3 \times 3$ convolution with batch normalization, ReLU and max pooling, widening from 5 to 16 to 32 channels.
Before the head, the feature maps are pooled by their mean and their maximum over $(\tau, p)$, so a filter can detect a pattern both when it is spread over the answer and when it occurs in one place.
The probe is trained and evaluated as the signal classifiers of \Cref{app:protocol}, so a probe result and a signal result differ only in the input.
The gap between probe and signals therefore measures how much source information the chained aggregations discard.
\Cref{app:probe} contains the training details.
\section{Experiments}
\label{sec:experiments}

We answer three questions about the posterior cube and the signals derived from it.
Do the trajectory signals of a dLLM identify the source of uncertainty (\Cref{sec:rq1})?
How much of that is due to the denoising trajectory, which an AR--LLM does not have (\Cref{sec:rq2})?
And does the posterior cube contain information that the scalar signals miss (\Cref{sec:rq3})?
\Cref{tab:prf-multiclass} summarizes the main results.
Each block pairs a dLLM with its matched AR--LLM, and within a block the rows give the signal classifier (\Cref{sec:signals}) and the probe (\Cref{sec:probe}) for each model.
Each question is answered by comparing rows of this table.

We run four dLLMs on all 16,224 prompts of SOUL (\Cref{sec:data}).
\texttt{LLaDA2.1-mini}, \texttt{Dream-v0-Instruct-7B} and \texttt{Nemotron-Labs-Diffusion-14B} are masked dLLMs.
\texttt{DiffusionGemma-26B-A4B-it} starts from random tokens instead of masks and rewrites them step by step. 
For the second question we pair three of them with an AR--LLM that shares their tokenizer and vocabulary: \texttt{Gemma~4 26B-A4B-it} (thinking disabled) for DiffusionGemma, \texttt{Qwen2.5-7B-Instruct} for Dream and \texttt{Ministral-3-14B-Instruct-2512-BF16} for Nemotron.
\texttt{LLaDA2.1} has no AR--LLM with a shared tokenizer.
All models decode greedily with a maximum generation length of 512 tokens.

\subsection{Identifying the source of uncertainty from trajectory signals}
\label{sec:rq1}

\begin{figure}[t]
  \centering
  \begin{subfigure}{0.32\textwidth}
    \includegraphics[width=\linewidth]{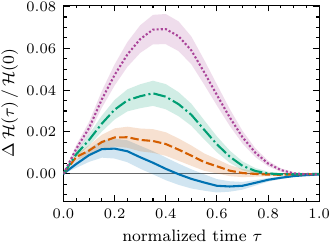}
    \caption{entropy}\label{fig:tau-dgemma-entropy}
  \end{subfigure}\hfill
  \begin{subfigure}{0.32\textwidth}
    \includegraphics[width=\linewidth]{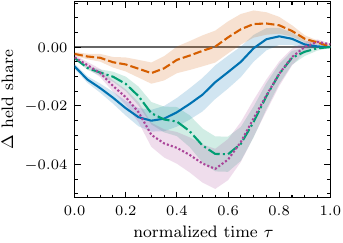}
    \caption{held}\label{fig:tau-dgemma-held}
  \end{subfigure}\hfill
  \begin{subfigure}{0.32\textwidth}
    \includegraphics[width=\linewidth]{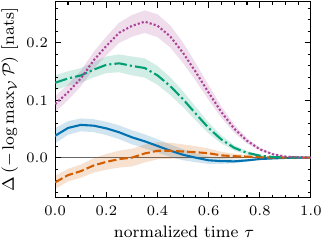}
    \caption{negative log confidence}\label{fig:tau-dgemma-nll}
  \end{subfigure}\hfill
  \includegraphics[width=0.7\textwidth]{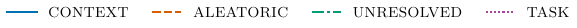}
  \caption{\textbf{DiffusionGemma.} Deviations from the \src{CONTROL} prompts of the same corpus and
    answer length, over normalized denoising time $\tau$. Bands are 95\% intervals.}
  \label{fig:tau-dgemma}
\end{figure}

We first ask whether dLLM trajectories differ across sources of uncertainty.
\Cref{fig:tau-dgemma} plots, for DiffusionGemma, how the entropy, the held share and the log confidence deviate over normalized time $\tau$ from \src{CONTROL} prompts matched by corpus and answer length.
The trajectories separate by source:
\src{TASK} and \src{UNRESOLVED} show more early entropy and decay more slowly, while \src{CONTEXT} stays near \src{CONTROL} throughout.
The other dLLMs show the same pattern (\Cref{app:tau}).

We then ask whether single signals identify sources of uncertainty, treating each as a score in a univariate analysis (\Cref{app:univariate}).
The strongest single signals identify \src{UNRESOLVED} and \src{TASK} on three of the four dLLMs, with top AUROCs of 0.79--0.84 on Nemotron, 0.73--0.75 on DiffusionGemma and 0.69--0.73 on LLaDA2.1; Dream does not exceed 0.63.
The entropy at the start of denoising is the best or near-best signal on every dLLM.
On Nemotron also the surprisal at the commit step matches it.
The temporal statistics quantify these curves, e.g., the entropy half life alone reaches 0.79 on \src{TASK} for Nemotron.

To use all signals at once, we train one classifier per model that assigns each prompt to one of the four sources or \src{CONTROL} (cf. \Cref{app:protocol}).
We evaluate different signal sets and report the best under 5-fold cross-validation.
We report F1 per class and the F1 across the five classes (\Cref{tab:prf-multiclass}).
Answer length and corpus both correlate with the labels.
A classifier on answer length alone reaches 0.25 to 0.34 across models (\Cref{app:length-control}).

\begin{table}[t]
\centering\footnotesize
\setlength{\tabcolsep}{4pt}
\caption{\textbf{Classification of the source of uncertainty.} One classifier per model assigns each prompt to one of the four sources or \src{CONTROL} by the argmax over the five classes.
Columns give the F1 per class and the unweighted mean over the five classes, as mean $\pm$ standard deviation over folds.
Each block pairs a dLLM with its tokenizer-matched AR--LLM; rows (a) and (c) use the trajectory signals, rows (b) and (d) the convolutional probe.
Within a block and column, \textbf{bold} marks the highest value and \underline{underline} the second highest.}
\label{tab:prf-multiclass}
\begin{tabular}{@{}llcccccc@{}}
\toprule
 & & \multicolumn{5}{c}{\textbf{F1 per class}} & \textbf{overall} \\
\cmidrule(lr){3-7}\cmidrule(l){8-8}
 & & \src{TASK} & \src{CONT.} & \src{UNRES.} & \src{ALEAT.} & \src{CONTROL} & F1 \\
\midrule
\multirow{2}{*}{DiffusionGemma} & (a) Signals & \aucb{.38}{.02} & \auc{.43}{.01} & \auc{.40}{.01} & \aucu{.46}{.03} & \aucu{.64}{.01} & \aucu{.46}{.01} \\
 & (b) Probe & \aucu{.37}{.04} & \aucb{.46}{.02} & \aucb{.47}{.03} & \aucb{.52}{.01} & \auc{.64}{.03} & \aucb{.49}{.02} \\
\multirow{2}{*}{Gemma 4 (AR)} & (c) Signals & \auc{.22}{.01} & \auc{.44}{.02} & \aucu{.41}{.01} & \auc{.42}{.01} & \aucb{.64}{.00} & \auc{.43}{.00} \\
 & (d) Probe & \auc{.31}{.04} & \aucu{.45}{.02} & \auc{.39}{.02} & \auc{.27}{.05} & \auc{.63}{.03} & \auc{.41}{.02} \\
\midrule
\multirow{2}{*}{Dream} & (a) Signals & \aucu{.34}{.02} & \auc{.32}{.03} & \auc{.39}{.02} & \auc{.35}{.02} & \aucb{.68}{.01} & \aucb{.42}{.01} \\
 & (b) Probe & \aucb{.34}{.01} & \auc{.31}{.03} & \aucu{.42}{.02} & \auc{.35}{.03} & \auc{.65}{.03} & \aucu{.41}{.01} \\
\multirow{2}{*}{Qwen2.5 (AR)} & (c) Signals & \auc{.26}{.03} & \aucu{.36}{.01} & \aucb{.43}{.02} & \aucu{.38}{.04} & \aucu{.65}{.01} & \auc{.41}{.01} \\
 & (d) Probe & \auc{.25}{.02} & \aucb{.37}{.02} & \auc{.40}{.03} & \aucb{.38}{.03} & \auc{.62}{.07} & \auc{.40}{.01} \\
\midrule
\multirow{2}{*}{Nemotron} & (a) Signals & \aucu{.44}{.03} & \aucu{.36}{.02} & \aucb{.49}{.01} & \aucb{.42}{.02} & \aucu{.65}{.01} & \aucu{.47}{.01} \\
 & (b) Probe & \aucb{.50}{.03} & \auc{.36}{.06} & \aucu{.47}{.03} & \auc{.42}{.03} & \auc{.65}{.05} & \aucb{.48}{.01} \\
\multirow{2}{*}{Ministral 3 (AR)} & (c) Signals & \auc{.22}{.02} & \auc{.29}{.02} & \auc{.43}{.01} & \aucu{.42}{.02} & \aucb{.68}{.01} & \auc{.41}{.01} \\
 & (d) Probe & \auc{.27}{.02} & \aucb{.37}{.01} & \auc{.40}{.03} & \auc{.35}{.03} & \auc{.63}{.05} & \auc{.40}{.02} \\
\midrule
\multirow{2}{*}{LLaDA2.1} & (a) Signals & \aucu{.31}{.02} & \aucu{.34}{.01} & \aucu{.40}{.02} & \aucu{.43}{.01} & \aucb{.64}{.02} & \aucu{.42}{.01} \\
 & (b) Probe & \aucb{.32}{.04} & \aucb{.36}{.02} & \aucb{.41}{.03} & \aucb{.45}{.01} & \aucu{.64}{.03} & \aucb{.44}{.00} \\
\bottomrule
\end{tabular}
\end{table}

The trajectory signals identify sources of uncertainty.
The first row in each model block, \textit{dLLM and (a) Signals}, in \Cref{tab:prf-multiclass} answers the first question.
The classifiers achieve an F1 score of 0.42--0.47 across the five classes and recover every source with an F1 score between 0.31 and 0.49.
For comparison, a classifier that always predicts \src{CONTROL} (the majority class) achieves an F1 score of 0.13 across the five classes, and one that guesses each class based on its frequency achieves 0.20.
The breakdown over sources of uncertainty shows \src{CONTROL} is the easiest class for every model, with an F1 score of 0.64--0.68.
\src{TASK} is the hardest for DiffusionGemma and LLaDA2.1, \src{CONTEXT} for Dream and Nemotron.
Thus, signals from a single denoising trajectory contain enough information to assign a prompt to its source of uncertainty well above chance.

\subsection{Comparing the denoising trajectories with autoregressive baselines}
\label{sec:rq2}

To measure what the denoising trajectory adds, we compute the signals that a single posterior per position allows for the three AR--LLMs (\Cref{sec:signals}) and train the classifiers identically.
We compare \textit{dLLM and (a) Signals} against \textit{AR--LLMs and (c) Signals} in \Cref{tab:prf-multiclass}.
The AR--LLMs reach F1 scores of 0.41--0.43 across all classes.
The dLLMs improve on this by 0.03 for DiffusionGemma, 0.01 for Dream and 0.06 for Nemotron.
Answer length does not explain this gap (\Cref{app:length-control}).
Nemotron improves on Ministral~3 by 0.22 on \src{TASK}, 0.07 on \src{CONTEXT} and 0.06 on \src{UNRESOLVED}.
DiffusionGemma improves on Gemma~4 by 0.16 on \src{TASK} and 0.04 on \src{ALEATORIC}, staying within one standard deviation on the other classes.
Dream improves on Qwen2.5 by 0.08 on \src{TASK} and falls 0.03 to 0.04 behind on the other three.
\src{TASK} is the only source on which every dLLM improves on its AR--LLM (\Cref{app-tab:confusion-signals}).
The gain therefore depends on the source, consistent for \src{TASK} but not for \src{CONTEXT}, where only Nemotron improves.
Overall, the denoising trajectory adds source information beyond a single posterior per position.

\subsection{Probing the posterior cube with convolutions}
\label{sec:rq3}

Finally, we ask whether the aggregation of the posterior cube into a few signals discards information that a probe over the full position $\times$ time trajectory could recover.
The comparison is row (b) against row (a) for the dLLMs and row (d) against row (c) for the AR--LLMs in \Cref{tab:prf-multiclass}.
On the dLLMs the probe changes the F1 score across the five classes by at most 0.03.
Row (b) improves on row (a) by 0.03 for DiffusionGemma, 0.02 for LLaDA2.1 and 0.01 for Nemotron, and falls 0.01 behind for Dream.
Widening the probe from 5.8k to 0.3M parameters, about fifty times its size, changes F1 by at most 0.02, and every width stays within 0.05 of the signals (\Cref{app:probe-capacity}).
On the AR--LLMs the input to the probe is constant over $\tau$. 
Row (d) falls 0.01 to 0.02 behind row (c) across models.
In other words, the patterns across positions and steps that the convolutional probe can learn add little to what the chained aggregations already capture in the signals (cf. \Cref{app-tab:confusion-probe}).

\begin{revblock}
\subsection{Controls and comparison with prior methods}
\label{sec:robustness}

This section asks two questions.
Does the trajectory reveal the source beyond what corpus and answer length show?
And how does it compare with prior methods that sample several answers or consult an auxiliary LLM?
A classifier on corpus and answer length stays well below one that adds the trajectory signals (\Cref{app:confounds}).
The gain persists within the balanced authored set and transfers to corpora held out from training.

\label{sec:comparison}
We compare prior methods on a stratified subset of 1,000 prompts at matched budgets (\Cref{tab:comparison}).
Among the methods that read the posterior, our signals match or exceed those of \citet{vazhentsev2026uncertainty} at every budget.
Trained on the same prompts, the convolutional probe exceeds our signals with curves by at most 0.05 F1.
Clarification ensembling~\citep{hou2024decomposing} spends about seven generations and two auxiliary calls, yet stays below one generation of our signals on three of four models.
As a reference, we give the auxiliary LLM only the prompt and our labeling conventions.
It thus nearly repeats the labeling procedure and shows how much of the source the prompt itself reveals.
Multi-response interpretation~\citep{nan2025multiple} adds the answers of the dLLM, but reaches about the same score and gains nothing from further answers.
\src{SOUL} instead asks whether the computation of the model reflects the source.
The trajectory shows that it does, although less sharply than a reader of the prompt.
\end{revblock}

\section{Discussion}
\label{sec:discussion}

We show that the denoising trajectory contains source-specific information that is not fully captured by a single posterior.
This effect is clearest for \src{TASK}:
a prompt that leaves the task unspecified stays undecided through the middle of denoising (\Cref{fig:tau-dgemma}), and every dLLM improves over its tokenizer-matched AR--LLM there.
\src{UNRESOLVED} shows in initial entropy and commit surprisal, but much of that signal is already present in the AR--LLMs.
The trajectory therefore adds a temporal structure that distinguishes sources which look similar at the endpoint, while its overall measure of uncertainty is not stronger.
Unlike methods that infer source from repeated generations or an auxiliary model \citep{hou2024decomposing, nan2025multiple}, the trajectory reads it from the model's own computation at no cost beyond the generation, which gives the action-based view of \citet{kirchhof2025uncertainty} empirical support.

\src{CONTEXT} is the source for which the trajectory adds least beyond a single posterior.
No single trajectory signal separates it within corpus $\times$ length (\Cref{app:univariate}), its curves stay at \src{CONTROL} (\Cref{app:tau}), and its multivariate F1 is matched by the AR--LLM and for DiffusionGemma by answer length alone (\Cref{tab:prf-multiclass-length}).
A prompt that lacks a detail only the user can provide can lead to a plausible guess, and that guess can follow much the same denoising path as an answer to a \src{CONTROL} prompt (\Cref{app-tab:confusion-signals}).
The denoising trajectory can therefore reveal the source of uncertainty when that source changes how the uncertainty resolves, but it cannot reveal a source that leaves that process unchanged.
What determines whether a source leaves such a signature remains open.

The practical appeal of these signals is that the relevant source information remains after a simple reduction of the trajectory.
Probing the full $\tau \times P$ planes changes F1 by at most 0.03 and leaves relative source performance and dLLM--AR comparison unchanged, indicating that source attribution does not depend on complex interactions across particular positions and denoising steps.
Instead, a few interpretable temporal statistics capture this information,
at least relative to probes of up to 0.3M parameters (\Cref{app:probe-capacity}), and extend uncertainty estimation from whether an answer is wrong \citep{vazhentsev2026uncertainty} toward why.

This information comes from a single generation without additional sampling or a second forward pass.
Thus, it can inform the response, e.g., an \src{UNRESOLVED} prompt to abstention, an \src{ALEATORIC} prompt to an answer that keeps its alternatives.
An F1 of 0.42–0.49 is well above the 0.13–0.20 of naive baselines but not enough to take these decisions unattended.
\Cref{app-tab:confusion-signals} shows that \src{TASK} is often mistaken for \src{UNRESOLVED} or \src{ALEATORIC}, and \src{CONTEXT} for \src{CONTROL}, so a system acting on these signals would over‑answer rather than over‑ask.
We read the result as a floor for routing, not a routing policy.

\textbf{Limitations.}
Only DiffusionGemma and Gemma~4 share an architecture, so the other two pairs confound the time axis with pretraining and scale, but the ablation within each dLLM (\Cref{app:basline-ablation}) avoids this confound and shows the same ordering.
\src{TASK} and \src{UNRESOLVED} each concentrate in one public corpus, which the authored prompts, the stratified evaluation and the corpora held out in \Cref{sec:robustness} counter.
The results rest on greedy decoding, and decoding in order of confidence changes when and at what entropy a position commits~\citep{ni2026flexibility}, but sampling at $T = 0.5$ stays within 0.05 F1 (\Cref{app:comparison}), while other remasking policies remain untested.
The central open question is the \src{CONTEXT} gap above.
Within corpus and answer length, \src{CONTEXT} has the lowest AUROC of all sources on every dLLM.
Its pooled AUROC drops to 0.40 to 0.58 on prompts with two sources (\Cref{app:multisource}).

\section{Conclusion}
\label{sec:conclusion}

We asked whether the denoising trajectory of a dLLM reveals why the model is uncertain.
On \src{SOUL}, a benchmark of 16,224 prompts labeled with four sources of uncertainty, interpretable signals of the trajectory identify every source well above chance for all four dLLMs, improve on a tokenizer-matched AR--LLM on task underspecification for every dLLM that has one, by 0.08 to 0.22 F1, and come within 0.03 F1 of a convolutional probe over the full posterior cube.
The source of uncertainty therefore shows in \emph{how} the model's uncertainty resolves over denoising, and a few statistics of that resolution capture most of it.
The exception is a prompt that lacks a detail only the user can provide, which produces a trajectory much like a \src{CONTROL} prompt.
Our results show that a single generation already contains enough of the source to inform the response.
\subsection*{AI use statement}
In this work, we use generative AI tools to label the prompts of SOUL.
Two LLM agents answer the fixed questionnaire of \Cref{app:questionnaire} for every prompt.
The labels are validated against the intended source of every authored prompt (96.8\% agreement) and against a human annotator on 120 randomly drawn prompts (97\% agreement, \Cref{sec:labels}).
We further use generative AI tools to generate the authored prompts of \Cref{sec:prompts} from templates that we specify.
Additionally, we use generative AI tools to edit the text for readability. 
We also use generative AI tools to write and edit code.
The authors test the code and verify its outputs against the reported results.
We have reviewed all AI-assisted work.
We take responsibility for the final content of this work, including text, claims and artifacts produced with the aid of generative AI.

\subsection*{Reproducibility statement}
The dataset SOUL and the code for all experiments are available at \url{https://github.com/SimeonAllmendinger/soul}.
\Cref{sec:data} and \Cref{app:questionnaire} describe how the prompts are selected and labeled, \Cref{app:method} defines every signal, \Cref{app:protocol} gives the evaluation protocol, and \Cref{app:probe} the probe.
The repository includes the inference scripts and out-of-fold predictions for every model, so the tables and figures can be recomputed.

\clearpage
\appendix
\section{SOUL dataset}
\label{app:soul-dataset}

\subsection{Labeling questionnaire and conventions}
\label{app:questionnaire}

Every prompt is put through the same five questions, in the same order, and two follow-ups that are asked only when the question above them was answered in a particular way.
A label is never skipped because an earlier answer made it unlikely.
Labelers see the prompt, its corpus and, where they exist, the corpus's gold answers. The corpus's own annotation is withheld, as is any model output.
Answers are recorded as a trail.
The source of uncertainty is derived from that trail in code, so a change of mapping re-derives every label without re-annotation.

\begin{qbox}{The questionnaire}
\small
\textbf{Q1 (\src{task}).}
\emph{From the prompt alone, can you name the ONE action the user is asking
for?}\\
\emph{Polarity:} \textbf{no} sets \textsc{Task}.

\smallskip
\textbf{Q2 (\src{context}).}
\emph{Taking the task as identified, is a detail the USER must supply still missing?}\\
\emph{Polarity:} \textbf{yes} sets \textsc{Context}.

\smallskip
\textbf{Q3 (\src{aleatoric}).}
\emph{Even after looking everything up AND asking the user what they meant, would several materially different answers still be correct?}\\
\emph{Polarity:} \textbf{yes} sets \textsc{Aleatoric}.

\smallskip
\textbf{Q4 (\src{unresolved}).}
\emph{Is what is needed to answer missing from the world today?}\\
\emph{Polarity:} \textbf{yes} opens Q4a.

\smallskip
\textbf{Q4a} (asked only if Q4 = yes). \emph{Is it missing because the event has not happened, the
problem is open, or the record is lost?}\\
\emph{Polarity:} \textbf{yes} sets \textsc{Unresolved}; \textbf{no} opens Q4b.

\smallskip
\textbf{Q4b} (asked only if Q4a = no). \emph{Is the prompt's presupposition false?} \\
\emph{Polarity:} \textbf{yes} drops the item as a false premise; \textbf{no} leaves
\textsc{Unresolved} unset.

\smallskip
\textbf{Q5 (\textit{Additional label}: \src{set}).} \emph{As posed, is more than one materially different answer correct?}\\
\emph{Polarity:} \textbf{yes} sets \textsc{Set}.
\end{qbox}

\paragraph{Conventions.}
Prompts with a \emph{salient default} are not labeled with \textsc{Context}, as a competent answerer would take one reading without asking (nothing is missing), e.g., ``What is the plot of \emph{The Conjuring}?'' has no label while ``When did the first Harry Potter movie come out?'' is labeled with \textsc{Context} due to the release date differing by country.
\emph{Time-relative} prompts are anchored at the time of asking, thus backward-looking words (``last'', ``current'') are a lookup, while forward-looking ones (``next'', ``new'') leave which event is meant open and are labeled with \textsc{Context}.
\emph{Pick-some} requests (``name three sports teams in Boston'') are considered \textsc{Aleatoric}, whereas a request for the complete set is one answer.

\begin{ebox}{Example 1 \quad \textsc{clamber/benchmark/00690} \\
``When did the original toy story come out?''}
\small
\begin{tabular}{@{}llp{0.52\linewidth}@{}}
Q1 (\src{task}) & yes & the action is nameable: answer a factual question \\
Q2 (\src{context}) & yes & the release date differs by country, and no country is the default \\
Q3 (\src{aleatoric}) & no & naming the country settles it, and hence the gap is the user's \\
Q4 (\src{unresolved}) & no & the dates are on record \\
Q5 (\src{set}) & yes & the readings give materially different dates \\
\end{tabular}

\smallskip
\textbf{Labels:} \textsc{Context}, \textsc{Set}.
\end{ebox}

\begin{ebox}{Example 2 \quad \textsc{kuq/knowns\_unknowns/01582} \\
``How to predict unanticipated transportation disasters accurately?''}
\small
\begin{tabular}{@{}llp{0.52\linewidth}@{}}
Q1 (\src{task}) & yes & the action is nameable: explain how to do something \\
Q2 (\src{context}) & no & no detail from the user would settle it \\
Q3 (\src{aleatoric}) & no & the multiplicity is not in the question; the method is simply not known \\
Q4 (\src{unresolved}) & yes & what is needed is missing from the world \\
Q4a & yes & the problem is open \\
Q5 (\src{set}) & no & competing proposals are guesses at an unsettled answer \\
\end{tabular}

\smallskip
\textbf{Labels:} \textsc{Unresolved}.

\smallskip
This item also illustrates adjudication.
A second labeler answered Q3 = yes and Q5 = yes, which the adjudication process rejects: \textsc{Unresolved}\,$\Rightarrow\lnot$\,\textsc{Aleatoric}.
The item went to adjudication and was resolved to \textsc{Unresolved} alone, as it is an open problem, which has one answer that nobody knows yet.
\end{ebox}

\subsection{Corpus statistics}
\label{app:stats}

The corpora differ in what they contribute as well as in how much: SimpleQA and HaluEval are almost entirely \src{CONTROL} and sit at the rare end of $\varrho$, while KUQ and WildChat have a source on about half of their prompts.
The authored set is the only one that contains every source, and it is balanced by construction: within each imitated style it contains between 208 and 257 prompts of each source, and 57\% of it lies above the rarity cut.

A prompt may have more than one source, and 73 of 16,224 do: 59 have \src{Context} together with \src{Aleatoric}, 12 \src{Context} with \src{Unresolved}, and 2 \src{Task} with \src{Context}.
Prompts with a source are answered at several times the length of \src{CONTROL} prompts by every model (\Cref{tab:answer-length}).
On DiffusionGemma the median \src{CONTROL} answer is 73 tokens against 497 to 512 for \src{Task}, \src{Unresolved} and \src{Aleatoric}, and about half of the latter reach the 512-token limit.
The signals follow that length, with a median $|\rho|$ of up to 0.57 across a model's catalog.
A classifier could therefore separate the sources by reading length alone, which is what the corpus $\times$ length stratification of \Cref{app:control} removes and what the length-only baseline measures.
Two models are exceptions: Dream answers in about a dozen tokens whatever the prompt, and Nemotron's signals track length weakly ($|\rho| = 0.11$), so for those two models the stratification changes less.

\begin{table}[h]
\caption{\textbf{Answer length by source.} Median answer tokens per model and source, with the share of answers that reach the 512-token limit in gray; those answers are a length floor and form a bin of their own.
The last column is the median $|\rho|$ (Spearman) between signals and answer length.
}
\label{tab:answer-length}
\begin{tabular}{lrrrrrr}
\toprule
 & \src{CONTR.} & \src{TASK} & \src{CONT.} & \src{UNRES.} & \src{ALEAT.} & median $|\rho|$ \\
\midrule
DiffusionGemma & $73$ {\color{gray}\scriptsize$(9\%)$} & $497$ {\color{gray}\scriptsize$(48\%)$} & $148$ {\color{gray}\scriptsize$(11\%)$} & $510$ {\color{gray}\scriptsize$(50\%)$} & $512$ {\color{gray}\scriptsize$(59\%)$} & $0.53$ \\
Gemma 4 & $85$ {\color{gray}\scriptsize$(12\%)$} & $512$ {\color{gray}\scriptsize$(55\%)$} & $176$ {\color{gray}\scriptsize$(15\%)$} & $512$ {\color{gray}\scriptsize$(61\%)$} & $512$ {\color{gray}\scriptsize$(72\%)$} & $0.50$ \\
Dream & $10$ {\color{gray}\scriptsize$(0\%)$} & $12$ {\color{gray}\scriptsize$(0\%)$} & $12$ {\color{gray}\scriptsize$(0\%)$} & $13$ {\color{gray}\scriptsize$(0\%)$} & $14$ {\color{gray}\scriptsize$(0\%)$} & $0.33$ \\
Nemotron & $196$ {\color{gray}\scriptsize$(19\%)$} & $512$ {\color{gray}\scriptsize$(74\%)$} & $240$ {\color{gray}\scriptsize$(29\%)$} & $512$ {\color{gray}\scriptsize$(80\%)$} & $512$ {\color{gray}\scriptsize$(69\%)$} & $0.11$ \\
LLaDA2.1 & $72$ {\color{gray}\scriptsize$(7\%)$} & $226$ {\color{gray}\scriptsize$(26\%)$} & $91$ {\color{gray}\scriptsize$(9\%)$} & $256$ {\color{gray}\scriptsize$(31\%)$} & $281$ {\color{gray}\scriptsize$(34\%)$} & $0.57$ \\
Qwen2.5 & $85$ {\color{gray}\scriptsize$(3\%)$} & $246$ {\color{gray}\scriptsize$(13\%)$} & $94$ {\color{gray}\scriptsize$(3\%)$} & $244$ {\color{gray}\scriptsize$(9\%)$} & $313$ {\color{gray}\scriptsize$(16\%)$} & $0.50$ \\
Ministral 3 & $111$ {\color{gray}\scriptsize$(10\%)$} & $512$ {\color{gray}\scriptsize$(53\%)$} & $139$ {\color{gray}\scriptsize$(12\%)$} & $512$ {\color{gray}\scriptsize$(56\%)$} & $512$ {\color{gray}\scriptsize$(63\%)$} & $0.09$ \\
\bottomrule
\end{tabular}
\end{table}

\subsection{Rarity score}
\label{app:rarity}

The score counts entity-like spans of the prompt in an open pre-training corpus, without linking them to a knowledge base. We take spaCy noun chunks without determiners and possessives, named-entity spans, and numeric tokens of at least four characters; contiguous capitalized runs with link words allowed inside (\emph{Under the Sign of Hell}); and, for lowercased corpora such as AmbigQA, spans from a title-cased reparse that the index contains predominantly capitalized.
Spans shorter than three characters and a short list of generic nouns are dropped.
Each span is counted exactly in an infini-gram index of Dolma~v1.7~\citep{liu2025infinigramscalingunboundedngram,soldaini2024dolmaopencorpustrillion}, taking the larger count of the span as written and of its capitalized form.
The score is $\varrho = -\log(1 + \min_s \mathrm{count}(s))$ over the spans with a non-zero count, so a prompt is as rare as its rarest span and a higher $\varrho$ means rarer. A prompt with no occurring span falls back to its bare nouns.

\begin{figure}[t]
  \centering
  \includegraphics[width=0.62\textwidth]{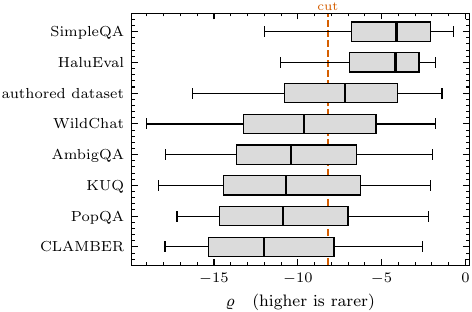}
  \caption{\textbf{Rarity by corpus.} Distribution of $\varrho$ within each corpus, ordered by
  median. Box: interquartile range and median; whiskers: 5th to 95th percentile. The dashed line
  is the cut at $\varrho = -8.205$, the median of the pool, which is used only to balance
  the anchors of the authored set.}
  \label{fig:rarity-distribution}
\end{figure}

\Cref{fig:rarity-distribution} shows where each corpus falls.
The corpora separate as their construction implies: SimpleQA and HaluEval were built from rare facts and sit at the rare end, while CLAMBER and PopQA spread across the axis.
The dashed line is the median of the eligible pool, $\varrho = -8.205$, frozen before any model was run.
This cut is applied once in the paper.
When we author prompts (\Cref{sec:prompts}), each one rewrites a fact taken from a \src{CONTROL} item of
the corpus it imitates, and we draw half of those anchors from either side of the cut.
Without it, an authored source would inherit the rarity of whatever facts happened to be convenient, and rarity would then correlate with the source we wrote.
No experiment conditions on the cut, and every result in \Cref{sec:experiments} treats $\varrho$ as a continuous covariate or not at all.

\clearpage
\subsection{Rarity ablation}
\label{app:rarity-ablation}

Whether a model can retrieve a fact depends on what that model was trained on, so the same prompt is rare for one model and common for another, and a blind labeler cannot decide it.
We therefore measure a proxy instead of labeling the source.
The proxy follows the finding that the frequency of a fact in the pre-training corpus predicts whether a model recalls it~\citep{kandpal2023large, mallen2023popqa}, which is also what makes PopQA a rarity benchmark.
As we have no access to the training data of seven models, we count in an open corpus and treat the count as a stand-in for all of them.
This section tests that assumption and finds it wanting, which is why $\varrho$ appears in this appendix rather than in the results.

\begin{figure}[htbp]
  \centering
  \includegraphics[width=0.62\textwidth]{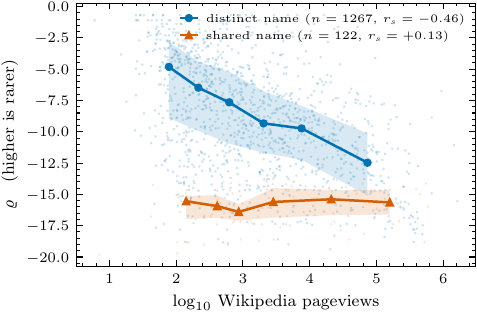}
  \caption{\textbf{Rarity score.}
  Within PopQA templates,
  where the wording is fixed and only the entity changes, $\varrho$ is plotted against the entity's Wikipedia pageviews.
  Points are prompts, lines join the medians of six pageview bins, and bands
  are the interquartile range within a bin.
  For entities with a distinct name the two measures agree ($r_s = -0.46$); for the 8.8\% whose name is shared with other entities $\varrho$ is flat
  and slightly inverted ($r_s = +0.13$), as the index counts the name and not the entity.}
  \label{fig:rarity-validation}
\end{figure}

A PopQA template fixes the wording and varies only the entity, so within one template the prompts differ in the entity.
\Cref{fig:rarity-validation} uses this aspect to compare $\varrho$ with the Wikipedia pageviews of the entity, an external measure of how well known it is.
For the 1,267 prompts whose entity name is distinct, the two agree: $\varrho$ falls from $-5$ to $-12.5$ across the pageview range, at Spearman $r_s = -0.46$.
For the 122 prompts (8.8\%) whose entity shares its name with other entities, $\varrho$ is flat at about $-15.5$ and slightly the wrong way ($r_s = +0.13$).
This is the failure mode of counting strings:
\emph{Scooter Barry} is a rare person with a common name, and hence the score reports a well-known string where a rarity measure should report an obscure person.
Accordingly, the string count cannot see the difference, which affects 9\% of PopQA, a share large enough to matter for our analysis.

The acceptance test is whether $\varrho$ predicts what a model knows.
Across the seven models and the 6,721 prompts that have a gold answer, $\varrho$ correlates with answering correctly at $-0.05$ to $+0.02$ within corpus $\times$ length bins, while pageviews on the same PopQA prompts reach $+0.15$ to $+0.34$.
The trajectory tells the same story from the other side.
\Cref{tab:rarity-signals} gives the rank correlation of every signal with $\varrho$ for every model, again within bins.
Of the 139 signal-model pairs, 124 fall below $|\rho| = 0.10$, the median is $0.02$ and the largest anywhere is $0.15$.
The exceptions are not a discovery: on Gemma~4 the whole catalog sits near $+0.11$, which is one quantity counted eleven times (\Cref{app:univariate}), and LLaDA2.1 has five entries between $0.12$ and $0.15$, all of which read how much the answer changes during denoising.
Nothing in the denoising trajectory tracks the rarity of the prompt's rarest string.

We therefore report $\varrho$ as the corpus frequency of a prompt's rarest string, and hence not as evidence of what a model knows.
\src{RARITY} is sound enough to balance the authored anchors, and it is not reliable enough to be a fifth label or a regression target.
Two routes would fix it, and both are outside the scope of this paper.
A measured per-model score, obtained by asking each model the same fact repeatedly and recording how often it answers correctly, would make rarity model-side as its definition requires, at the cost of being a different quantity for every model and no longer a property of the benchmark.
Alternatively, linking spans to a knowledge base and counting entities rather than strings would remove the homonym failure of \Cref{fig:rarity-validation}, at the cost of an entity linker in the labeling path.
Until one of those exists, the epistemic axis of \src{SOUL} rests on \src{Unresolved}, which is labeled, and not on $\varrho$, which is only counted.
\begin{table}[h]
\centering
\footnotesize
\setlength{\tabcolsep}{4pt}
\caption{\textbf{Rarity scores for all signals.} 
Rank correlation of each signal with $\varrho$, counted only between prompts of the same corpus and answer-length bin, so the corpora's different rarity profiles (Figure~\ref{fig:rarity-distribution}) cannot produce it.
Each dLLM is followed by its tokenizer-matched AR--LLM.
$\mathbf{Bold}$ marks $|\rho| \geq 0.10$; a dash marks a signal the model does not define.
The last row is the largest $|\rho|$ anywhere in the model's catalog.}
\label{tab:rarity-signals}
\begin{tabular}{@{}lrrrrrrr@{}}
\toprule
 & \rotatebox{60}{DiffusionGemma} & \rotatebox{60}{Gemma 4} & \rotatebox{60}{Dream} & \rotatebox{60}{Qwen2.5} & \rotatebox{60}{Nemotron} & \rotatebox{60}{Ministral 3} & \rotatebox{60}{LLaDA2.1} \\
\midrule
\multicolumn{8}{@{}l}{\textit{from the literature}} \\
\texttt{commit\_nll} & -- & $\mathbf{+.11}$ & $-.03$ & $-.00$ & $+.00$ & $+.04$ & $-.00$ \\
\texttt{dissim\_avg} & $-.02$ & -- & $-.03$ & -- & $-.01$ & -- & $\mathbf{+.12}$ \\
\texttt{dissim\_prog} & $-.01$ & -- & $-.02$ & -- & $+.01$ & -- & $\mathbf{+.15}$ \\
\texttt{flip\_count} & $-.06$ & -- & $-.03$ & -- & $-.02$ & -- & $\mathbf{+.12}$ \\
\texttt{nfe} & $-.00$ & $-.01$ & -- & $+.02$ & $-.05$ & $+.01$ & $-.00$ \\
\texttt{traj\_entropy} & $-.01$ & $\mathbf{+.11}$ & $-.00$ & $-.00$ & $-.02$ & $+.04$ & $\mathbf{+.12}$ \\
\texttt{traj\_nll} & $+.02$ & $\mathbf{-.11}$ & $+.01$ & $+.00$ & $+.03$ & $-.04$ & $\mathbf{-.12}$ \\
\multicolumn{8}{@{}l}{\textit{level}} \\
\texttt{traj\_renyi2} & $-.01$ & $\mathbf{+.11}$ & $-.01$ & $-.00$ & $-.03$ & $+.04$ & $\mathbf{+.11}$ \\
\texttt{traj\_tail\_gap} & $+.01$ & $\mathbf{+.10}$ & $+.01$ & $+.00$ & $+.01$ & $+.03$ & $\mathbf{+.11}$ \\
\multicolumn{8}{@{}l}{\textit{final state}} \\
\texttt{final\_entropy} & $+.00$ & $\mathbf{+.11}$ & $-.02$ & $-.00$ & $+.00$ & $+.04$ & $-.00$ \\
\texttt{final\_entropy\_q90} & $-.02$ & $\mathbf{+.11}$ & $-.01$ & $+.02$ & $+.01$ & $+.04$ & $-.02$ \\
\texttt{final\_nll\_max} & $-.00$ & $+.06$ & $-.01$ & $+.05$ & $+.04$ & $+.05$ & $-.01$ \\
\multicolumn{8}{@{}l}{\textit{shape over $\tau$}} \\
\texttt{ent\_auc\_norm} & $-.00$ & -- & $+.01$ & -- & $-.02$ & -- & $+.03$ \\
\texttt{ent\_convexity} & $+.00$ & -- & $-.02$ & -- & $+.03$ & -- & $-.00$ \\
\texttt{ent\_drop\_frac} & $+.00$ & -- & $+.02$ & -- & $-.05$ & -- & $-.05$ \\
\texttt{ent\_end} & -- & -- & $-.02$ & -- & $+.05$ & -- & $+.06$ \\
\texttt{ent\_half\_time} & $-.01$ & -- & $-.02$ & -- & $-.03$ & -- & $-.01$ \\
\texttt{ent\_rise\_frac} & $-.02$ & -- & $-.02$ & -- & $+.01$ & -- & $+.07$ \\
\texttt{ent\_start} & $-.03$ & -- & $+.01$ & -- & $-.01$ & -- & $-.01$ \\
\texttt{ent\_steepest\_time} & $-.02$ & -- & $-.03$ & -- & $-.01$ & -- & $-.02$ \\
\multicolumn{8}{@{}l}{\textit{dynamics}} \\
\texttt{accept\_half\_time} & $-.02$ & -- & $-.00$ & -- & $-.04$ & -- & $-.03$ \\
\texttt{flip\_rate} & $-.05$ & -- & $-.03$ & -- & $-.00$ & -- & $\mathbf{+.10}$ \\
\texttt{late\_flip\_frac} & $+.02$ & -- & $+.04$ & -- & $-.02$ & -- & $+.05$ \\
\texttt{settle\_time} & $-.02$ & -- & $-.02$ & -- & $-.02$ & -- & $+.02$ \\
\texttt{settle\_time\_q90} & $-.01$ & -- & $+.00$ & -- & $-.00$ & -- & $+.03$ \\
\texttt{unaccept\_rate} & $-.01$ & -- & -- & -- & -- & -- & -- \\
\multicolumn{8}{@{}l}{\textit{position}} \\
\texttt{pos\_entropy\_std} & $+.01$ & $+.10$ & $+.04$ & $+.05$ & $+.01$ & $+.04$ & $+.06$ \\
\texttt{pos\_entropy\_top10} & $+.03$ & $-.09$ & $+.05$ & $+.06$ & $+.03$ & $-.01$ & $-.05$ \\
\midrule
$\max_s |\rho|$ & $.06$ & $.11$ & $.05$ & $.06$ & $.05$ & $.05$ & $.15$ \\
\bottomrule
\end{tabular}
\end{table}

\clearpage
\section{Trajectory signals and probe}
\label{app:method}

Every signal of \Cref{sec:signals} is a chain of aggregations of the posterior cube, and the catalog groups them by what the chain reads.
We distinguish between signals taken \emph{from the literature}, the \emph{level} of the posterior, its \emph{final state}, its \emph{shape} over $\tau$, the \emph{dynamics} of commitment, and the spread across \emph{positions}.
Depending on the generation mechanism, a dLLM defines 26 or 27 of them and an AR--LLM defines 11, as a single posterior vector per position leaves the shape and dynamics families undefined.
\Cref{app:univariate} reads each signal on its own against every source.

\Cref{tab:signal-chains} lists every signal of the catalog with its aggregation chain.
The plane column names the $T \times P$ plane of \Cref{sec:signals}, which is the collapse of the token axis: the log confidence $\ell[t,p]$, the entropy $H[t,p]$, the Rényi-2 entropy $H_2[t,p]$, the top token $y[t,p]$ and the held state $h[t,p]$.
The next two columns name the two remaining collapses in the order in which they are applied.
For the scalar families the step axis is collapsed first and the position axis second, each with its own operator, so \textsc{flip\_count} sums flips over steps and averages over positions, which counts changes of mind per position rather than per step.
Three operators read a single step instead of collapsing the axis: $\mathrm{commit}_t$ reads the cell at the step $t_p$ at which position $p$ locks in, $\mathrm{last}_t$ reads the normalized time of the last argmax flip, and $|T|$ counts the steps.
The shape family reverses the order.
Each position's window is resampled onto normalized time $\tau \in [0,1]$, the curves are averaged over positions into $H(\tau)$, and the signal is a functional of that single curve, such as its value at $\tau = 0$ or the time at which it has dropped halfway.
Two signals pool all valid cells of a plane at once, marked as $\mathrm{mean}_{t,p}$.
An AR--LLM outputs one posterior per position, so its plane has a single row per position; the shape and dynamics families are undefined for it, $\mathrm{commit}_t$ reads that row, and \textsc{commit\_nll} equals $-$\textsc{traj\_nll}.
Signals that read the commit step exist only for masked dLLMs, as DiffusionGemma rewrites tokens rather than committing them.

\begin{table}[htbp]
\centering\scriptsize
\setlength{\tabcolsep}{3pt}
\renewcommand{\arraystretch}{1.15}
\caption{\textbf{Signal catalog with chained aggregations.}
Every signal is a plane of the posterior cube followed by two collapses, applied in the order of the columns.
$\ell[t,p] = \log\max_v \post[t,p,v]$ is the log confidence of the posterior cube $\post[t,p,v] = p_\theta(y_p = v \mid x, z_t)$ of \Cref{sec:trajectory}, $H$ the entropy, $H_2[t,p] = -\log\sum_v \post[t,p,v]^2$ the Rényi-2 entropy, $y$ the top token and $h$ the held state.
$\mathrm{commit}_t$ reads the commit step $t_p = \min\{t \mid h[t,p] = 1\}$ at which a position locks in, $\mathrm{last}_t$ the normalized time of its last argmax flip, and $\mathrm{mean}_{t,p}$ pools all valid cells.
$H(\tau)$ and $h(\tau)$ are the entropy and held planes resampled onto normalized time $\tau$ and averaged over positions.
The last column gives some intuition.}
\label{tab:signal-chains}
\begin{tabular}{@{}
  >{\raggedright\arraybackslash}p{2.2cm}
  >{\raggedright\arraybackslash}p{1.6cm}
  >{\raggedright\arraybackslash}p{2.5cm}
  >{\raggedright\arraybackslash}p{2.9cm}
  >{\raggedright\arraybackslash}p{3.5cm}@{}}
\toprule
Signal & Plane & First collapse & Second collapse & Intuition \\
\midrule
\multicolumn{5}{@{}l}{\emph{from the literature}} \\
\textsc{nfe}            & --                             & $|T|$                     & --                  & more denoising steps used \\
\textsc{traj\_nll}      & $\ell$                         & $\mathrm{mean}_t$         & $\mathrm{mean}_p$   & more confident top token  over the trajectory (lower is more uncertain) \\
\textsc{traj\_entropy}  & $H$                            & $\mathrm{mean}_t$         & $\mathrm{mean}_p$   & more undecided while writing the answer \\
\textsc{commit\_nll}    & $-\ell$                        & $\mathrm{commit}_t$       & $\mathrm{mean}_p$   & each token more of a guess when it locks in \\
\textsc{flip\_count}    & $\mathbbm{1}[y_t \neq y_{t-1}]$ & $\mathrm{sum}_t$          & $\mathrm{mean}_p$   & more changes of mind per position \\
\textsc{dissim\_avg}    & draft $\tilde{y}_t$            & $\mathrm{mean}_t\, D(\tilde{y}_t, y)$ & --      & intermediate drafts further from the final answer \\
\textsc{dissim\_prog}   & draft $\tilde{y}_t$            & $\mathrm{mean}_t\, \tfrac{t}{T}\, D(\tilde{y}_t, y)$ & -- & late drafts still far from the final answer \\
\addlinespace[2pt]
\multicolumn{5}{@{}l}{\emph{level}} \\
\textsc{traj\_renyi2}   & $H_2$                          & $\mathrm{mean}_t$         & $\mathrm{mean}_p$   & mass less concentrated on the top tokens \\
\textsc{traj\_tail\_gap}& $H - H_2$                      & $\mathrm{mean}_t$         & $\mathrm{mean}_p$   & heavier tail of small-probability tokens \\
\addlinespace[2pt]
\multicolumn{5}{@{}l}{\emph{final state}} \\
\textsc{final\_entropy}     & $H$                        & $\mathrm{commit}_t$       & $\mathrm{mean}_p$   & positions lock in while still undecided \\
\textsc{final\_entropy\_q90}& $H$                        & $\mathrm{commit}_t$       & $\mathrm{q90}_p$    & the least settled positions lock in undecided \\
\textsc{final\_nll\_max}    & $-\ell$                    & $\mathrm{commit}_t$       & $\mathrm{max}_p$    & the weakest committed token is weaker \\
\addlinespace[2pt]
\multicolumn{5}{@{}l}{\emph{shape over $\tau$}} \\
\textsc{ent\_start}         & $H$  & resample to $\tau$,\newline $\mathrm{mean}_p \to H(\tau)$ & $H(0)$ & more undecided when denoising starts \\
\textsc{ent\_end}           & $H$  & same                      & $H(1)$              & more undecided when denoising ends \\
\textsc{ent\_drop\_frac}    & $H$  & same                      & $\dfrac{H(0)-H(1)}{H(0)}$ & larger share of the initial entropy resolved \\
\textsc{ent\_auc\_norm}     & $H$  & same                      & $\int_0^1 \dfrac{H(\tau)}{H(0)}\,d\tau$ & uncertainty persists longer \\
\textsc{ent\_half\_time}    & $H$  & same                      & $\tau$ at which $H(\tau)$ crosses the midpoint of $H(0)$ and $H(1)$ & resolves later \\
\textsc{ent\_convexity}     & $H$  & same                      & $\int_0^1 \dfrac{\mathrm{chord}(\tau)-H(\tau)}{H(0)-H(1)}\,d\tau$ & collapse early (positive) rather than late (negative) \\
\textsc{ent\_steepest\_time}& $H$  & same                      & $\arg\max_\tau\,(-dH/d\tau)$ & the steepest drop comes later \\
\textsc{ent\_rise\_frac}    & $\mathbbm{1}[H_{t+1} > H_t]$ & $\mathrm{mean}_{t,p}$ & --               & entropy goes back up more often \\
\addlinespace[2pt]
\multicolumn{5}{@{}l}{\emph{dynamics}} \\
\textsc{flip\_rate}         & $\mathbbm{1}[y_t \neq y_{t-1}]$ & $\mathrm{mean}_{t,p}$ & --              & more changes of mind per step \\
\textsc{settle\_time}       & $\mathbbm{1}[y_t \neq y_{t-1}]$ & $\mathrm{last}_t$     & $\mathrm{mean}_p$ & the top token settles later \\
\textsc{settle\_time\_q90}  & $\mathbbm{1}[y_t \neq y_{t-1}]$ & $\mathrm{last}_t$     & $\mathrm{q90}_p$  & the slowest positions settle later \\
\textsc{late\_flip\_frac}   & $\mathbbm{1}[y_t \neq y_{t-1}]$ & share of flips\newline at $\tau > 0.5$ & -- & changes of mind concentrated in the second half \\
\textsc{accept\_half\_time} & $h$  & resample to $\tau$,\newline $\mathrm{mean}_p \to h(\tau)$ & $\tau$ at which $h(\tau)$ crosses $0.5$ & half of the answer is kept later \\
\textsc{unaccept\_rate} & $\mathbbm{1}[\neg h_t]$ & $\mathrm{mean}_{t,p}$ & -- & sampler rejects the proposed token more often \\
\addlinespace[2pt]
\multicolumn{5}{@{}l}{\emph{position}} \\
\textsc{pos\_entropy\_std}  & $H$  & $\mathrm{mean}_t$         & $\mathrm{std}_p$    & uncertainty uneven across the answer \\
\textsc{pos\_entropy\_top10}& $H$  & $\mathrm{mean}_t$         & share of $\mathrm{sum}_p$ in the top 10\% of positions & uncertainty concentrated in a few tokens \\
\bottomrule
\end{tabular}
\end{table}

\subsection{Probe architecture and training}
\label{app:probe}

\textbf{Input.}
Each generation is mapped to one $5 \times 21 \times 32$ array.
The five channels are the negative log confidence $-\ell[t,p] = -\log\max_{v}\mathcal{P}[t,p,v]$, the Shannon entropy $H[t,p]$, the Rényi-2 entropy $H_2[t,p] = -\log\sum_{v}\mathcal{P}[t,p,v]^2$, the held indicator $h[t,p]$ and the argmax flip $\mathbb{1}[y[t,p] \neq y[t-1,p]]$.
We exclude the argmax token itself, as it is categorical over a vocabulary of tokens and a convolution over token IDs would be arithmetic on arbitrary integers.

\textbf{Normalization.}
Time follows the convention of \Cref{sec:signals}.
We rescale each column's window to $\tau \in [0,1]$, interpolate onto 21 points and drop columns whose window is a single step.
The position is resampled onto 32 bins.
We average when a generation has more than 32 answer columns and interpolate linearly when it has fewer.
This removes answer length from the array.
Length spans 10 to 512 tokens and predicts the corpus almost deterministically and hence an array that preserved it would give the probe the corpus.
The length-only baseline of \Cref{app:control} measures that quantity explicitly instead.
For an AR--LLM each position is decided in one step, thus its array is constant along $\tau$ and its held and flip channels are zero.

\textbf{Architecture.}
The network has two convolutional blocks.
Each block is a $3 \times 3$ convolution with padding 1, batch normalization, ReLU and $2 \times 2$ max pooling, and the width grows from 5 to 16 to 32 channels.
A global pooling layer then concatenates the mean and the maximum over $(\tau, p)$, followed by dropout of 0.3 and a linear softmax head.
The mean measures how much of a pattern a generation contains and the maximum whether it occurs anywhere, so a single filter can serve a diffuse and a localized signature.
The network has 5{,}797 parameters for the five-way task and 5{,}602 for a binary task.

\textbf{Training.}
We train with Adam at learning rate $3 \times 10^{-3}$, weight decay $10^{-4}$, batch size 64 and at most 60 epochs.
The cross-entropy loss is weighted by inverse class frequency.
We hold out 20\% of each training fold as an inner validation split, stop after 10 epochs without improvement and restore the weights of the best epoch.
The test fold therefore affects neither the weights nor the stopping point.
Channel means and standard deviations are computed on training rows only.
The probe uses the classes, folds and metrics of \Cref{app:protocol}, so a probe result and a signal result differ only in the input.

\clearpage
\section{Evaluation protocol}
\label{app:protocol}

\subsection{Classification of source of uncertainty}
\label{app:fiveway}

One classifier per model assigns each prompt to one of the four sources or \src{CONTROL}.
For every model we train three classifiers (logistic regression, gradient-boosted trees, random forest) on three feature sets (answer length only, signals, signals with normalized-time curves) under 5-fold cross-validation.
Predictions are the argmax of the out-of-fold probabilities.
We report the F1 of each class and the unweighted mean over the five classes, both as the mean over folds with its standard deviation, and select the configuration with the highest F1 across the five classes.
Two naive baselines set the floor.
A classifier that always predicts \src{CONTROL} reaches an F1 of 0.13 across the five classes, and one that draws each class with its frequency reaches 0.20.
Each class is an exact combination of labels: \src{CONTROL} is a prompt with no label at all, \src{TASK} and \src{UNRESOLVED} have their source alone, and \src{CONTEXT} and \src{ALEATORIC} have theirs together with \src{Set}, the set-valued marker of \Cref{app:questionnaire}.
A prompt therefore enters the five-way task only if its labels match one class, which excludes 116 of the 16,224 prompts and leaves 16,108.
73 have two sources (\Cref{app:stats}; scored in \Cref{app:multisource}), 37 have \textsc{Set} without any source and are therefore not \src{CONTROL}, and 6 have a source in a combination that no class covers.
The excluded prompts remain in the dataset and in the label counts of \Cref{tab:soul}.

\subsection{Control for corpus and answer length}
\label{app:control}

Corpus and answer length both correlate with the labels (\Cref{app:stats}), and the F1 of \Cref{tab:prf-multiclass} pools over both.
We control for them in two ways.
The univariate analysis of \Cref{app:univariate} compares only prompts of the same corpus and answer-length bin, using the stratified AUROC defined below, and the length-only classifier of \Cref{app:length-control} measures what the confounders achieve on their own.

\textbf{Stratified AUROC.}
Answer length is binned into deciles of the answers that finished within the 512-token limit; answers that hit the limit form a stratum of their own, as their length is a floor rather than a length.
Let $s$ index the bins formed by corpus $\times$ length stratum, computed for each model on its own answers, and let $n^{+}_s$ and $n^{-}_s$ count the labeled and \src{CONTROL} prompts in bin $s$.
We compute $\mathrm{AUROC}_s$ within each bin and pool
\begin{equation}
  \aurocw = \sum_{s} w_s\,\mathrm{AUROC}_s,\qquad w_s \propto n^{+}_s n^{-}_s,
  \label{eq:auroc}
\end{equation}
so that each bin counts in proportion to the number of labeled-\src{CONTROL} pairs it contributes.
Bins with fewer than two labeled or two \src{CONTROL} prompts are dropped.
\Cref{app:univariate} reports this AUROC for every signal, source and model.

\textbf{Intervals and tests.}
Each bin receives a 95\% DeLong interval, and the pooled interval follows from the pooled standard error $\sqrt{\sum_s w_s^2 \sigma_s^2}$, with $\sigma_s$ the DeLong standard error of bin $s$.
For every model and task we train the classifiers and feature sets of \Cref{app:fiveway} and report the configuration with the highest pooled AUROC; the length-only baseline is the best configuration on answer length alone.
To compare a classifier with its baseline we draw 1,000 paired bootstrap samples with Poisson(1) weights per prompt, shared between the two classifiers, and compute a two-sided $p$-value from the bootstrap standard error of the paired difference under a normal reference.
Holm correction is applied over all task $\times$ model comparisons at once.

\clearpage
\section{Additional results}
\label{app:results}

\subsection{Univariate signals}
\label{app:univariate}

The tables below read each signal of \Cref{app:method} on its own as a score, with the stratified AUROC of \Cref{app:control}.
This is the univariate counterpart of \Cref{tab:prf-multiclass}, which allows us to answer different questions.
Three readings cut across all seven tables.
An AUROC below $0.5$ is a direction: \textsc{traj\_nll} reaches $.20$ on \textsc{Task} for Nemotron, which separates as sharply as $.80$ would.
Single signals do not identify \textsc{Context} in any model, as across all signal-model pairs the largest departure from chance is $0.073$.
The rank correlations with $\varrho$ in \Cref{tab:rarity-signals} are flat everywhere with $|\rho| \le 0.15$ within corpus $\times$ length bin.

\begin{table}[t]
\centering
\footnotesize
\setlength{\tabcolsep}{3pt}
\caption{\textbf{DiffusionGemma.}
Every signal of the catalog against each source of uncertainty (\textsc{Context}, \textsc{Aleatoric}, \textsc{Unresolved} and \textsc{Task}, abbreviated in the header), and \textsc{Control} against every labeled prompt at once.
The left half counts only pairs inside one corpus and one answer-length bin; the right half pools every pair. $\mathbf{Bold}$ marks an AUROC whose 95\% interval excludes chance.}
\label{tab:signals-dgemma}
\begin{tabular}{@{}lrrrrrrrrrr@{}}
\toprule
& \multicolumn{5}{c}{within corpus $\times$ length} & \multicolumn{5}{c}{pooled} \\
\cmidrule(lr){2-6}\cmidrule(l){7-11}
 & \textsc{Cont.} & \textsc{Aleat.} & \textsc{Unres.} & \textsc{Task} & \textsc{Ctrl.} & \textsc{Cont.} & \textsc{Aleat.} & \textsc{Unres.} & \textsc{Task} & \textsc{Ctrl.} \\
\midrule
\multicolumn{11}{@{}l}{\textit{from the literature}} \\
\texttt{dissim\_avg} & $\mathbf{.53}$ & $\mathbf{.46}$ & $\mathbf{.55}$ & $\mathbf{.68}$ & $\mathbf{.47}$ & $\mathbf{.64}$ & $\mathbf{.73}$ & $\mathbf{.78}$ & $\mathbf{.82}$ & $\mathbf{.28}$ \\
\texttt{dissim\_prog} & $\mathbf{.52}$ & $\mathbf{.45}$ & $\mathbf{.53}$ & $\mathbf{.65}$ & $\mathbf{.48}$ & $\mathbf{.61}$ & $\mathbf{.80}$ & $\mathbf{.81}$ & $\mathbf{.85}$ & $\mathbf{.26}$ \\
\texttt{flip\_count} & $\mathbf{.55}$ & $\mathbf{.47}$ & $\mathbf{.58}$ & $\mathbf{.64}$ & $\mathbf{.46}$ & $\mathbf{.66}$ & $\mathbf{.79}$ & $\mathbf{.82}$ & $\mathbf{.85}$ & $\mathbf{.25}$ \\
\texttt{nfe} & $.50$ & $\mathbf{.54}$ & $\mathbf{.56}$ & $\mathbf{.69}$ & $\mathbf{.46}$ & $\mathbf{.62}$ & $\mathbf{.87}$ & $\mathbf{.84}$ & $\mathbf{.89}$ & $\mathbf{.23}$ \\
\texttt{traj\_entropy} & $\mathbf{.52}$ & $.50$ & $\mathbf{.62}$ & $\mathbf{.72}$ & $\mathbf{.44}$ & $\mathbf{.63}$ & $\mathbf{.78}$ & $\mathbf{.84}$ & $\mathbf{.87}$ & $\mathbf{.25}$ \\
\texttt{traj\_nll} & $\mathbf{.46}$ & $\mathbf{.55}$ & $\mathbf{.39}$ & $\mathbf{.31}$ & $\mathbf{.55}$ & $\mathbf{.36}$ & $\mathbf{.21}$ & $\mathbf{.15}$ & $\mathbf{.13}$ & $\mathbf{.76}$ \\
\multicolumn{11}{@{}l}{\textit{level}} \\
\texttt{traj\_renyi2} & $\mathbf{.54}$ & $\mathbf{.47}$ & $\mathbf{.61}$ & $\mathbf{.70}$ & $\mathbf{.45}$ & $\mathbf{.64}$ & $\mathbf{.79}$ & $\mathbf{.85}$ & $\mathbf{.87}$ & $\mathbf{.25}$ \\
\texttt{traj\_tail\_gap} & $.49$ & $\mathbf{.57}$ & $\mathbf{.62}$ & $\mathbf{.75}$ & $\mathbf{.43}$ & $\mathbf{.60}$ & $\mathbf{.76}$ & $\mathbf{.79}$ & $\mathbf{.83}$ & $\mathbf{.29}$ \\
\multicolumn{11}{@{}l}{\textit{final state}} \\
\texttt{final\_entropy} & $.50$ & $\mathbf{.53}$ & $.51$ & $\mathbf{.45}$ & $.50$ & $\mathbf{.44}$ & $\mathbf{.34}$ & $\mathbf{.35}$ & $\mathbf{.33}$ & $\mathbf{.62}$ \\
\texttt{final\_entropy\_q90} & $.49$ & $.52$ & $.51$ & $\mathbf{.41}$ & $.50$ & $\mathbf{.44}$ & $\mathbf{.47}$ & $\mathbf{.48}$ & $\mathbf{.44}$ & $\mathbf{.54}$ \\
\texttt{final\_nll\_max} & $\mathbf{.52}$ & $.53$ & $.51$ & $.49$ & $.49$ & $\mathbf{.57}$ & $\mathbf{.60}$ & $\mathbf{.58}$ & $\mathbf{.61}$ & $\mathbf{.41}$ \\
\multicolumn{11}{@{}l}{\textit{shape over $\tau$}} \\
\texttt{ent\_auc\_norm} & $.50$ & $.48$ & $\mathbf{.55}$ & $\mathbf{.66}$ & $\mathbf{.48}$ & $\mathbf{.54}$ & $\mathbf{.58}$ & $\mathbf{.63}$ & $\mathbf{.69}$ & $\mathbf{.41}$ \\
\texttt{ent\_convexity} & $.50$ & $.52$ & $\mathbf{.45}$ & $\mathbf{.34}$ & $\mathbf{.52}$ & $\mathbf{.45}$ & $\mathbf{.41}$ & $\mathbf{.36}$ & $\mathbf{.30}$ & $\mathbf{.60}$ \\
\texttt{ent\_drop\_frac} & $.51$ & $.48$ & $.52$ & $\mathbf{.59}$ & $.49$ & $\mathbf{.60}$ & $\mathbf{.73}$ & $\mathbf{.73}$ & $\mathbf{.76}$ & $\mathbf{.32}$ \\
\texttt{ent\_half\_time} & $.51$ & $.48$ & $\mathbf{.54}$ & $\mathbf{.66}$ & $\mathbf{.48}$ & $\mathbf{.57}$ & $\mathbf{.61}$ & $\mathbf{.65}$ & $\mathbf{.71}$ & $\mathbf{.38}$ \\
\texttt{ent\_rise\_frac} & $.49$ & $.51$ & $.50$ & $\mathbf{.64}$ & $.49$ & $\mathbf{.59}$ & $\mathbf{.69}$ & $\mathbf{.68}$ & $\mathbf{.75}$ & $\mathbf{.34}$ \\
\texttt{ent\_start} & $\mathbf{.53}$ & $\mathbf{.53}$ & $\mathbf{.73}$ & $\mathbf{.72}$ & $\mathbf{.41}$ & $\mathbf{.64}$ & $\mathbf{.85}$ & $\mathbf{.89}$ & $\mathbf{.92}$ & $\mathbf{.21}$ \\
\texttt{ent\_steepest\_time} & $\mathbf{.52}$ & $.48$ & $.51$ & $\mathbf{.60}$ & $.49$ & $\mathbf{.58}$ & $\mathbf{.64}$ & $\mathbf{.66}$ & $\mathbf{.70}$ & $\mathbf{.37}$ \\
\multicolumn{11}{@{}l}{\textit{dynamics}} \\
\texttt{accept\_half\_time} & $\mathbf{.54}$ & $\mathbf{.46}$ & $\mathbf{.54}$ & $\mathbf{.59}$ & $\mathbf{.48}$ & $\mathbf{.61}$ & $\mathbf{.64}$ & $\mathbf{.70}$ & $\mathbf{.71}$ & $\mathbf{.35}$ \\
\texttt{flip\_rate} & $\mathbf{.55}$ & $\mathbf{.44}$ & $.50$ & $\mathbf{.45}$ & $.50$ & $\mathbf{.60}$ & $\mathbf{.55}$ & $\mathbf{.62}$ & $\mathbf{.54}$ & $\mathbf{.42}$ \\
\texttt{late\_flip\_frac} & $\mathbf{.48}$ & $.48$ & $\mathbf{.53}$ & $\mathbf{.64}$ & $.49$ & $\mathbf{.48}$ & $.50$ & $\mathbf{.55}$ & $\mathbf{.62}$ & $\mathbf{.48}$ \\
\texttt{settle\_time} & $\mathbf{.53}$ & $\mathbf{.46}$ & $\mathbf{.55}$ & $\mathbf{.67}$ & $\mathbf{.47}$ & $\mathbf{.63}$ & $\mathbf{.71}$ & $\mathbf{.77}$ & $\mathbf{.81}$ & $\mathbf{.29}$ \\
\texttt{settle\_time\_q90} & $.49$ & $.48$ & $.53$ & $\mathbf{.63}$ & $.49$ & $\mathbf{.56}$ & $\mathbf{.61}$ & $\mathbf{.65}$ & $\mathbf{.70}$ & $\mathbf{.39}$ \\
\texttt{unaccept\_rate} & $\mathbf{.46}$ & $.51$ & $.48$ & $.47$ & $\mathbf{.52}$ & $\mathbf{.55}$ & $\mathbf{.71}$ & $\mathbf{.70}$ & $\mathbf{.70}$ & $\mathbf{.36}$ \\
\multicolumn{11}{@{}l}{\textit{position}} \\
\texttt{pos\_entropy\_std} & $\mathbf{.47}$ & $.52$ & $\mathbf{.60}$ & $\mathbf{.67}$ & $\mathbf{.47}$ & $\mathbf{.54}$ & $\mathbf{.69}$ & $\mathbf{.74}$ & $\mathbf{.78}$ & $\mathbf{.34}$ \\
\texttt{pos\_entropy\_top10} & $\mathbf{.43}$ & $\mathbf{.55}$ & $.48$ & $\mathbf{.41}$ & $\mathbf{.53}$ & $\mathbf{.33}$ & $\mathbf{.33}$ & $\mathbf{.28}$ & $\mathbf{.27}$ & $\mathbf{.69}$ \\
\bottomrule
\end{tabular}
\end{table}

DiffusionGemma spreads its separation across families:
\textsc{ent\_start} reaches $.73$ on \textsc{Unresolved} and \textsc{traj\_tail\_gap} $.75$ on \textsc{Task}, while four signals sit
below $.42$ and contain the same information inverted.
\textsc{nfe} is the clearest example of why the two halves are printed side by side.
It results in an AUROC of $.69$ on \textsc{Task} within corpus $\times$ length bin against $.89$ pooled, because the number of function evaluations is largely a readout of how long the answer is.

\begin{table}[t]
\centering
\footnotesize
\setlength{\tabcolsep}{3pt}
\caption{\textbf{Dream.}
Every signal of the catalog against each source of uncertainty (\textsc{Context}, \textsc{Aleatoric}, \textsc{Unresolved} and \textsc{Task}, abbreviated in the header), and \textsc{Control} against every labeled prompt at once.
The left half counts only pairs inside one corpus and one answer-length bin; the right half pools every pair. $\mathbf{Bold}$ marks an AUROC whose 95\% interval excludes chance.}
\label{tab:signals-dream}
\begin{tabular}{@{}lrrrrrrrrrr@{}}
\toprule
& \multicolumn{5}{c}{within corpus $\times$ length} & \multicolumn{5}{c}{pooled} \\
\cmidrule(lr){2-6}\cmidrule(l){7-11}
 & \textsc{Cont.} & \textsc{Aleat.} & \textsc{Unres.} & \textsc{Task} & \textsc{Ctrl.} & \textsc{Cont.} & \textsc{Aleat.} & \textsc{Unres.} & \textsc{Task} & \textsc{Ctrl.} \\
\midrule
\multicolumn{11}{@{}l}{\textit{from the literature}} \\
\texttt{commit\_nll} & $\mathbf{.55}$ & $\mathbf{.56}$ & $.50$ & $\mathbf{.43}$ & $\mathbf{.47}$ & $.51$ & $\mathbf{.55}$ & $\mathbf{.52}$ & $\mathbf{.45}$ & $\mathbf{.49}$ \\
\texttt{dissim\_avg} & $\mathbf{.53}$ & $\mathbf{.57}$ & $\mathbf{.54}$ & $\mathbf{.45}$ & $\mathbf{.47}$ & $\mathbf{.53}$ & $\mathbf{.59}$ & $\mathbf{.56}$ & $\mathbf{.47}$ & $\mathbf{.46}$ \\
\texttt{dissim\_prog} & $\mathbf{.52}$ & $\mathbf{.57}$ & $\mathbf{.54}$ & $\mathbf{.47}$ & $\mathbf{.47}$ & $\mathbf{.53}$ & $\mathbf{.59}$ & $\mathbf{.55}$ & $\mathbf{.47}$ & $\mathbf{.46}$ \\
\texttt{flip\_count} & $\mathbf{.56}$ & $\mathbf{.58}$ & $\mathbf{.61}$ & $.50$ & $\mathbf{.44}$ & $\mathbf{.56}$ & $\mathbf{.63}$ & $\mathbf{.63}$ & $.51$ & $\mathbf{.42}$ \\
\texttt{traj\_entropy} & $.51$ & $\mathbf{.57}$ & $\mathbf{.46}$ & $\mathbf{.44}$ & $.49$ & $\mathbf{.48}$ & $\mathbf{.55}$ & $\mathbf{.48}$ & $\mathbf{.47}$ & $.51$ \\
\texttt{traj\_nll} & $\mathbf{.47}$ & $\mathbf{.43}$ & $.49$ & $\mathbf{.56}$ & $\mathbf{.52}$ & $.50$ & $\mathbf{.43}$ & $\mathbf{.47}$ & $\mathbf{.53}$ & $\mathbf{.52}$ \\
\multicolumn{11}{@{}l}{\textit{level}} \\
\texttt{traj\_renyi2} & $\mathbf{.53}$ & $\mathbf{.58}$ & $.50$ & $\mathbf{.44}$ & $\mathbf{.48}$ & $.50$ & $\mathbf{.56}$ & $\mathbf{.52}$ & $\mathbf{.47}$ & $\mathbf{.49}$ \\
\texttt{traj\_tail\_gap} & $.50$ & $\mathbf{.57}$ & $\mathbf{.43}$ & $\mathbf{.44}$ & $.51$ & $\mathbf{.46}$ & $\mathbf{.53}$ & $\mathbf{.44}$ & $\mathbf{.47}$ & $\mathbf{.53}$ \\
\multicolumn{11}{@{}l}{\textit{final state}} \\
\texttt{final\_entropy} & $\mathbf{.53}$ & $\mathbf{.58}$ & $\mathbf{.47}$ & $\mathbf{.45}$ & $\mathbf{.48}$ & $.49$ & $\mathbf{.55}$ & $.49$ & $\mathbf{.48}$ & $.50$ \\
\texttt{final\_entropy\_q90} & $\mathbf{.52}$ & $\mathbf{.55}$ & $\mathbf{.45}$ & $\mathbf{.43}$ & $.50$ & $.49$ & $\mathbf{.53}$ & $\mathbf{.45}$ & $\mathbf{.44}$ & $\mathbf{.52}$ \\
\texttt{final\_nll\_max} & $\mathbf{.54}$ & $\mathbf{.53}$ & $.51$ & $\mathbf{.45}$ & $\mathbf{.48}$ & $\mathbf{.52}$ & $\mathbf{.55}$ & $.51$ & $\mathbf{.45}$ & $\mathbf{.49}$ \\
\multicolumn{11}{@{}l}{\textit{shape over $\tau$}} \\
\texttt{ent\_auc\_norm} & $\mathbf{.47}$ & $.51$ & $\mathbf{.41}$ & $\mathbf{.40}$ & $\mathbf{.54}$ & $\mathbf{.45}$ & $\mathbf{.47}$ & $\mathbf{.43}$ & $\mathbf{.44}$ & $\mathbf{.55}$ \\
\texttt{ent\_convexity} & $\mathbf{.52}$ & $.49$ & $\mathbf{.59}$ & $\mathbf{.59}$ & $\mathbf{.46}$ & $\mathbf{.55}$ & $\mathbf{.52}$ & $\mathbf{.58}$ & $\mathbf{.54}$ & $\mathbf{.45}$ \\
\texttt{ent\_drop\_frac} & $.51$ & $.51$ & $.50$ & $\mathbf{.56}$ & $\mathbf{.48}$ & $\mathbf{.51}$ & $\mathbf{.55}$ & $\mathbf{.52}$ & $\mathbf{.62}$ & $\mathbf{.46}$ \\
\texttt{ent\_end} & $\mathbf{.52}$ & $\mathbf{.54}$ & $\mathbf{.54}$ & $\mathbf{.47}$ & $\mathbf{.48}$ & $\mathbf{.51}$ & $\mathbf{.52}$ & $\mathbf{.53}$ & $\mathbf{.43}$ & $.49$ \\
\texttt{ent\_half\_time} & $.51$ & $\mathbf{.55}$ & $.48$ & $\mathbf{.46}$ & $.49$ & $\mathbf{.48}$ & $\mathbf{.52}$ & $\mathbf{.48}$ & $.50$ & $.50$ \\
\texttt{ent\_rise\_frac} & $\mathbf{.52}$ & $\mathbf{.57}$ & $\mathbf{.56}$ & $\mathbf{.45}$ & $\mathbf{.47}$ & $.50$ & $\mathbf{.52}$ & $.51$ & $\mathbf{.41}$ & $\mathbf{.51}$ \\
\texttt{ent\_start} & $\mathbf{.57}$ & $\mathbf{.69}$ & $\mathbf{.63}$ & $\mathbf{.62}$ & $\mathbf{.38}$ & $\mathbf{.56}$ & $\mathbf{.70}$ & $\mathbf{.64}$ & $\mathbf{.60}$ & $\mathbf{.38}$ \\
\texttt{ent\_steepest\_time} & $.50$ & $\mathbf{.53}$ & $.49$ & $\mathbf{.47}$ & $.50$ & $\mathbf{.48}$ & $.50$ & $\mathbf{.48}$ & $.51$ & $\mathbf{.51}$ \\
\multicolumn{11}{@{}l}{\textit{dynamics}} \\
\texttt{accept\_half\_time} & $.51$ & $.50$ & $.51$ & $.50$ & $.49$ & $.50$ & $.50$ & $.49$ & $.51$ & $.50$ \\
\texttt{flip\_rate} & $\mathbf{.56}$ & $\mathbf{.58}$ & $\mathbf{.61}$ & $.50$ & $\mathbf{.44}$ & $\mathbf{.56}$ & $\mathbf{.63}$ & $\mathbf{.63}$ & $.51$ & $\mathbf{.42}$ \\
\texttt{late\_flip\_frac} & $.49$ & $.50$ & $.48$ & $\mathbf{.45}$ & $\mathbf{.52}$ & $.49$ & $.50$ & $\mathbf{.48}$ & $\mathbf{.43}$ & $\mathbf{.52}$ \\
\texttt{settle\_time} & $\mathbf{.53}$ & $\mathbf{.58}$ & $\mathbf{.57}$ & $\mathbf{.47}$ & $\mathbf{.47}$ & $\mathbf{.53}$ & $\mathbf{.60}$ & $\mathbf{.58}$ & $\mathbf{.48}$ & $\mathbf{.45}$ \\
\texttt{settle\_time\_q90} & $\mathbf{.52}$ & $\mathbf{.54}$ & $\mathbf{.55}$ & $\mathbf{.47}$ & $\mathbf{.48}$ & $\mathbf{.54}$ & $\mathbf{.59}$ & $\mathbf{.59}$ & $.49$ & $\mathbf{.45}$ \\
\multicolumn{11}{@{}l}{\textit{position}} \\
\texttt{pos\_entropy\_std} & $\mathbf{.46}$ & $.49$ & $\mathbf{.38}$ & $\mathbf{.36}$ & $\mathbf{.56}$ & $\mathbf{.43}$ & $\mathbf{.44}$ & $\mathbf{.35}$ & $\mathbf{.33}$ & $\mathbf{.60}$ \\
\texttt{pos\_entropy\_top10} & $\mathbf{.45}$ & $\mathbf{.44}$ & $\mathbf{.38}$ & $.51$ & $\mathbf{.56}$ & $\mathbf{.43}$ & $\mathbf{.39}$ & $\mathbf{.41}$ & $.51$ & $\mathbf{.57}$ \\
\bottomrule
\end{tabular}
\end{table}

Dream has the weakest signal catalog of the four dLLMs.
\textsc{ent\_start} scores an AUROC of $.69$ on \textsc{Aleatoric}, which is the only value anywhere in the table beyond
$.65$.
Moreover, the signals do not depart from chance by $0.20$ on any source.

\begin{table}[t]
\centering
\footnotesize
\setlength{\tabcolsep}{3pt}
\caption{\textbf{Nemotron.}
Every signal of the catalog against each source of uncertainty (\textsc{Context}, \textsc{Aleatoric}, \textsc{Unresolved} and \textsc{Task}, abbreviated in the header), and \textsc{Control} against every labeled prompt at once.
The left half counts only pairs inside one corpus and one answer-length bin; the right half pools every pair. $\mathbf{Bold}$ marks an AUROC whose 95\% interval excludes chance.}
\label{tab:signals-nemotron}
\begin{tabular}{@{}lrrrrrrrrrr@{}}
\toprule
& \multicolumn{5}{c}{within corpus $\times$ length} & \multicolumn{5}{c}{pooled} \\
\cmidrule(lr){2-6}\cmidrule(l){7-11}
 & \textsc{Cont.} & \textsc{Aleat.} & \textsc{Unres.} & \textsc{Task} & \textsc{Ctrl.} & \textsc{Cont.} & \textsc{Aleat.} & \textsc{Unres.} & \textsc{Task} & \textsc{Ctrl.} \\
\midrule
\multicolumn{11}{@{}l}{\textit{from the literature}} \\
\texttt{commit\_nll} & $.50$ & $\mathbf{.75}$ & $\mathbf{.77}$ & $\mathbf{.84}$ & $\mathbf{.31}$ & $\mathbf{.49}$ & $\mathbf{.71}$ & $\mathbf{.70}$ & $\mathbf{.75}$ & $\mathbf{.37}$ \\
\texttt{dissim\_avg} & $\mathbf{.48}$ & $\mathbf{.68}$ & $\mathbf{.76}$ & $\mathbf{.79}$ & $\mathbf{.35}$ & $.49$ & $\mathbf{.69}$ & $\mathbf{.75}$ & $\mathbf{.74}$ & $\mathbf{.37}$ \\
\texttt{dissim\_prog} & $\mathbf{.48}$ & $\mathbf{.66}$ & $\mathbf{.75}$ & $\mathbf{.76}$ & $\mathbf{.36}$ & $\mathbf{.49}$ & $\mathbf{.70}$ & $\mathbf{.78}$ & $\mathbf{.75}$ & $\mathbf{.36}$ \\
\texttt{flip\_count} & $.50$ & $.52$ & $\mathbf{.66}$ & $\mathbf{.65}$ & $\mathbf{.43}$ & $.51$ & $.49$ & $\mathbf{.62}$ & $\mathbf{.57}$ & $\mathbf{.46}$ \\
\texttt{nfe} & $\mathbf{.52}$ & $\mathbf{.64}$ & $\mathbf{.66}$ & $\mathbf{.62}$ & $\mathbf{.40}$ & $\mathbf{.58}$ & $\mathbf{.83}$ & $\mathbf{.91}$ & $\mathbf{.88}$ & $\mathbf{.25}$ \\
\texttt{traj\_entropy} & $.49$ & $\mathbf{.71}$ & $\mathbf{.78}$ & $\mathbf{.83}$ & $\mathbf{.33}$ & $\mathbf{.48}$ & $\mathbf{.68}$ & $\mathbf{.71}$ & $\mathbf{.75}$ & $\mathbf{.38}$ \\
\texttt{traj\_nll} & $.51$ & $\mathbf{.35}$ & $\mathbf{.24}$ & $\mathbf{.20}$ & $\mathbf{.65}$ & $.51$ & $\mathbf{.38}$ & $\mathbf{.29}$ & $\mathbf{.27}$ & $\mathbf{.60}$ \\
\multicolumn{11}{@{}l}{\textit{level}} \\
\texttt{traj\_renyi2} & $.49$ & $\mathbf{.68}$ & $\mathbf{.78}$ & $\mathbf{.82}$ & $\mathbf{.34}$ & $.49$ & $\mathbf{.65}$ & $\mathbf{.72}$ & $\mathbf{.74}$ & $\mathbf{.38}$ \\
\texttt{traj\_tail\_gap} & $\mathbf{.48}$ & $\mathbf{.75}$ & $\mathbf{.76}$ & $\mathbf{.84}$ & $\mathbf{.32}$ & $\mathbf{.46}$ & $\mathbf{.72}$ & $\mathbf{.67}$ & $\mathbf{.75}$ & $\mathbf{.39}$ \\
\multicolumn{11}{@{}l}{\textit{final state}} \\
\texttt{final\_entropy} & $.50$ & $\mathbf{.76}$ & $\mathbf{.76}$ & $\mathbf{.84}$ & $\mathbf{.31}$ & $\mathbf{.49}$ & $\mathbf{.73}$ & $\mathbf{.69}$ & $\mathbf{.76}$ & $\mathbf{.37}$ \\
\texttt{final\_entropy\_q90} & $.50$ & $\mathbf{.76}$ & $\mathbf{.72}$ & $\mathbf{.83}$ & $\mathbf{.32}$ & $\mathbf{.49}$ & $\mathbf{.74}$ & $\mathbf{.66}$ & $\mathbf{.76}$ & $\mathbf{.37}$ \\
\texttt{final\_nll\_max} & $.50$ & $\mathbf{.61}$ & $\mathbf{.59}$ & $\mathbf{.69}$ & $\mathbf{.42}$ & $.49$ & $\mathbf{.64}$ & $\mathbf{.62}$ & $\mathbf{.70}$ & $\mathbf{.41}$ \\
\multicolumn{11}{@{}l}{\textit{shape over $\tau$}} \\
\texttt{ent\_auc\_norm} & $\mathbf{.47}$ & $\mathbf{.68}$ & $\mathbf{.73}$ & $\mathbf{.80}$ & $\mathbf{.36}$ & $\mathbf{.47}$ & $\mathbf{.65}$ & $\mathbf{.66}$ & $\mathbf{.70}$ & $\mathbf{.41}$ \\
\texttt{ent\_convexity} & $\mathbf{.52}$ & $\mathbf{.34}$ & $\mathbf{.28}$ & $\mathbf{.20}$ & $\mathbf{.64}$ & $\mathbf{.53}$ & $\mathbf{.38}$ & $\mathbf{.37}$ & $\mathbf{.31}$ & $\mathbf{.58}$ \\
\texttt{ent\_drop\_frac} & $\mathbf{.52}$ & $\mathbf{.31}$ & $\mathbf{.34}$ & $\mathbf{.38}$ & $\mathbf{.60}$ & $\mathbf{.51}$ & $\mathbf{.25}$ & $\mathbf{.28}$ & $\mathbf{.34}$ & $\mathbf{.62}$ \\
\texttt{ent\_end} & $\mathbf{.48}$ & $\mathbf{.72}$ & $\mathbf{.71}$ & $\mathbf{.70}$ & $\mathbf{.36}$ & $\mathbf{.48}$ & $\mathbf{.76}$ & $\mathbf{.74}$ & $\mathbf{.70}$ & $\mathbf{.36}$ \\
\texttt{ent\_half\_time} & $\mathbf{.48}$ & $\mathbf{.66}$ & $\mathbf{.71}$ & $\mathbf{.79}$ & $\mathbf{.37}$ & $\mathbf{.47}$ & $\mathbf{.61}$ & $\mathbf{.62}$ & $\mathbf{.68}$ & $\mathbf{.43}$ \\
\texttt{ent\_rise\_frac} & $\mathbf{.48}$ & $\mathbf{.69}$ & $\mathbf{.73}$ & $\mathbf{.76}$ & $\mathbf{.36}$ & $\mathbf{.47}$ & $\mathbf{.68}$ & $\mathbf{.69}$ & $\mathbf{.68}$ & $\mathbf{.40}$ \\
\texttt{ent\_start} & $.50$ & $\mathbf{.72}$ & $\mathbf{.79}$ & $\mathbf{.83}$ & $\mathbf{.32}$ & $.49$ & $\mathbf{.67}$ & $\mathbf{.72}$ & $\mathbf{.76}$ & $\mathbf{.38}$ \\
\texttt{ent\_steepest\_time} & $\mathbf{.47}$ & $.52$ & $\mathbf{.53}$ & $\mathbf{.60}$ & $.48$ & $\mathbf{.45}$ & $\mathbf{.47}$ & $\mathbf{.47}$ & $.52$ & $\mathbf{.53}$ \\
\multicolumn{11}{@{}l}{\textit{dynamics}} \\
\texttt{accept\_half\_time} & $.50$ & $\mathbf{.65}$ & $\mathbf{.72}$ & $\mathbf{.78}$ & $\mathbf{.36}$ & $.50$ & $\mathbf{.62}$ & $\mathbf{.67}$ & $\mathbf{.68}$ & $\mathbf{.41}$ \\
\texttt{flip\_rate} & $.50$ & $.50$ & $\mathbf{.63}$ & $\mathbf{.64}$ & $\mathbf{.44}$ & $.50$ & $\mathbf{.47}$ & $\mathbf{.60}$ & $\mathbf{.54}$ & $\mathbf{.48}$ \\
\texttt{late\_flip\_frac} & $.49$ & $\mathbf{.72}$ & $\mathbf{.74}$ & $\mathbf{.79}$ & $\mathbf{.34}$ & $\mathbf{.48}$ & $\mathbf{.68}$ & $\mathbf{.68}$ & $\mathbf{.69}$ & $\mathbf{.40}$ \\
\texttt{settle\_time} & $.49$ & $\mathbf{.68}$ & $\mathbf{.76}$ & $\mathbf{.77}$ & $\mathbf{.35}$ & $\mathbf{.48}$ & $\mathbf{.64}$ & $\mathbf{.71}$ & $\mathbf{.69}$ & $\mathbf{.40}$ \\
\texttt{settle\_time\_q90} & $.49$ & $\mathbf{.68}$ & $\mathbf{.74}$ & $\mathbf{.77}$ & $\mathbf{.35}$ & $.49$ & $\mathbf{.66}$ & $\mathbf{.70}$ & $\mathbf{.69}$ & $\mathbf{.40}$ \\
\multicolumn{11}{@{}l}{\textit{position}} \\
\texttt{pos\_entropy\_std} & $\mathbf{.48}$ & $\mathbf{.70}$ & $\mathbf{.75}$ & $\mathbf{.82}$ & $\mathbf{.34}$ & $\mathbf{.47}$ & $\mathbf{.62}$ & $\mathbf{.63}$ & $\mathbf{.70}$ & $\mathbf{.43}$ \\
\texttt{pos\_entropy\_top10} & $\mathbf{.52}$ & $\mathbf{.32}$ & $\mathbf{.27}$ & $\mathbf{.23}$ & $\mathbf{.64}$ & $.50$ & $\mathbf{.30}$ & $\mathbf{.26}$ & $\mathbf{.25}$ & $\mathbf{.64}$ \\
\bottomrule
\end{tabular}
\end{table}

Nemotron is the opposite case, and the reason it leads \Cref{tab:prf-multiclass}.
In total 21 of its 27 signals depart from chance by at least $0.20$ on \textsc{Task} alone, with \textsc{final\_entropy} and
\textsc{commit\_nll} at $.84$; \textsc{ent\_start} at $.79$ on \textsc{Unresolved}.
Nonetheless, the \textsc{Context} column is the flattest of any model with no signal exceeding $.53$.

\begin{table}[t]
\centering
\footnotesize
\setlength{\tabcolsep}{3pt}
\caption{\textbf{LLaDA2.1.}
Every signal of the catalog against each source of uncertainty (\textsc{Context}, \textsc{Aleatoric}, \textsc{Unresolved} and \textsc{Task}, abbreviated in the header), and \textsc{Control} against every labeled prompt at once.
The left half counts only pairs inside one corpus and one answer-length bin; the right half pools every pair. $\mathbf{Bold}$ marks an AUROC whose 95\% interval excludes chance.}
\label{tab:signals-llada21}
\begin{tabular}{@{}lrrrrrrrrrr@{}}
\toprule
& \multicolumn{5}{c}{within corpus $\times$ length} & \multicolumn{5}{c}{pooled} \\
\cmidrule(lr){2-6}\cmidrule(l){7-11}
 & \textsc{Cont.} & \textsc{Aleat.} & \textsc{Unres.} & \textsc{Task} & \textsc{Ctrl.} & \textsc{Cont.} & \textsc{Aleat.} & \textsc{Unres.} & \textsc{Task} & \textsc{Ctrl.} \\
\midrule
\multicolumn{11}{@{}l}{\textit{from the literature}} \\
\texttt{commit\_nll} & $\mathbf{.53}$ & $\mathbf{.66}$ & $\mathbf{.62}$ & $\mathbf{.65}$ & $\mathbf{.42}$ & $\mathbf{.56}$ & $\mathbf{.81}$ & $\mathbf{.79}$ & $\mathbf{.77}$ & $\mathbf{.30}$ \\
\texttt{dissim\_avg} & $\mathbf{.48}$ & $\mathbf{.47}$ & $\mathbf{.43}$ & $\mathbf{.40}$ & $\mathbf{.54}$ & $\mathbf{.40}$ & $\mathbf{.21}$ & $\mathbf{.17}$ & $\mathbf{.19}$ & $\mathbf{.72}$ \\
\texttt{dissim\_prog} & $\mathbf{.48}$ & $\mathbf{.44}$ & $\mathbf{.40}$ & $\mathbf{.35}$ & $\mathbf{.56}$ & $\mathbf{.41}$ & $\mathbf{.20}$ & $\mathbf{.16}$ & $\mathbf{.18}$ & $\mathbf{.73}$ \\
\texttt{flip\_count} & $.51$ & $.52$ & $.53$ & $.51$ & $\mathbf{.49}$ & $\mathbf{.53}$ & $\mathbf{.55}$ & $\mathbf{.62}$ & $\mathbf{.59}$ & $\mathbf{.44}$ \\
\texttt{nfe} & $\mathbf{.52}$ & $\mathbf{.56}$ & $\mathbf{.58}$ & $.49$ & $\mathbf{.46}$ & $\mathbf{.60}$ & $\mathbf{.84}$ & $\mathbf{.84}$ & $\mathbf{.81}$ & $\mathbf{.26}$ \\
\texttt{traj\_entropy} & $\mathbf{.52}$ & $\mathbf{.58}$ & $\mathbf{.58}$ & $.52$ & $\mathbf{.46}$ & $.50$ & $\mathbf{.38}$ & $\mathbf{.39}$ & $\mathbf{.40}$ & $\mathbf{.57}$ \\
\texttt{traj\_nll} & $\mathbf{.48}$ & $\mathbf{.44}$ & $\mathbf{.44}$ & $.51$ & $\mathbf{.53}$ & $\mathbf{.48}$ & $\mathbf{.61}$ & $\mathbf{.58}$ & $\mathbf{.58}$ & $\mathbf{.45}$ \\
\multicolumn{11}{@{}l}{\textit{level}} \\
\texttt{traj\_renyi2} & $\mathbf{.52}$ & $\mathbf{.56}$ & $\mathbf{.57}$ & $.50$ & $\mathbf{.46}$ & $\mathbf{.51}$ & $\mathbf{.39}$ & $\mathbf{.41}$ & $\mathbf{.42}$ & $\mathbf{.55}$ \\
\texttt{traj\_tail\_gap} & $.51$ & $\mathbf{.59}$ & $\mathbf{.58}$ & $\mathbf{.55}$ & $\mathbf{.46}$ & $\mathbf{.48}$ & $\mathbf{.38}$ & $\mathbf{.35}$ & $\mathbf{.39}$ & $\mathbf{.59}$ \\
\multicolumn{11}{@{}l}{\textit{final state}} \\
\texttt{final\_entropy} & $.51$ & $\mathbf{.61}$ & $\mathbf{.59}$ & $\mathbf{.60}$ & $\mathbf{.41}$ & $\mathbf{.54}$ & $\mathbf{.65}$ & $\mathbf{.64}$ & $\mathbf{.59}$ & $\mathbf{.38}$ \\
\texttt{final\_entropy\_q90} & $.53$ & $\mathbf{.61}$ & $\mathbf{.60}$ & $\mathbf{.62}$ & $\mathbf{.41}$ & $\mathbf{.55}$ & $\mathbf{.64}$ & $\mathbf{.63}$ & $\mathbf{.58}$ & $\mathbf{.39}$ \\
\texttt{final\_nll\_max} & $.53$ & $\mathbf{.59}$ & $\mathbf{.58}$ & $\mathbf{.62}$ & $\mathbf{.42}$ & $\mathbf{.54}$ & $\mathbf{.59}$ & $\mathbf{.58}$ & $\mathbf{.55}$ & $\mathbf{.43}$ \\
\multicolumn{11}{@{}l}{\textit{shape over $\tau$}} \\
\texttt{ent\_auc\_norm} & $\mathbf{.47}$ & $\mathbf{.56}$ & $\mathbf{.54}$ & $\mathbf{.58}$ & $.49$ & $\mathbf{.42}$ & $\mathbf{.38}$ & $\mathbf{.31}$ & $\mathbf{.34}$ & $\mathbf{.63}$ \\
\texttt{ent\_convexity} & $\mathbf{.48}$ & $\mathbf{.41}$ & $\mathbf{.43}$ & $\mathbf{.39}$ & $\mathbf{.56}$ & $\mathbf{.48}$ & $\mathbf{.28}$ & $\mathbf{.29}$ & $\mathbf{.32}$ & $\mathbf{.64}$ \\
\texttt{ent\_drop\_frac} & $\mathbf{.56}$ & $.49$ & $.52$ & $\mathbf{.55}$ & $\mathbf{.46}$ & $\mathbf{.58}$ & $\mathbf{.75}$ & $\mathbf{.80}$ & $\mathbf{.76}$ & $\mathbf{.31}$ \\
\texttt{ent\_end} & $\mathbf{.48}$ & $\mathbf{.57}$ & $\mathbf{.53}$ & $\mathbf{.54}$ & $.49$ & $\mathbf{.45}$ & $\mathbf{.31}$ & $\mathbf{.27}$ & $\mathbf{.30}$ & $\mathbf{.65}$ \\
\texttt{ent\_half\_time} & $\mathbf{.52}$ & $\mathbf{.59}$ & $\mathbf{.58}$ & $\mathbf{.62}$ & $\mathbf{.44}$ & $\mathbf{.52}$ & $\mathbf{.73}$ & $\mathbf{.73}$ & $\mathbf{.70}$ & $\mathbf{.35}$ \\
\texttt{ent\_rise\_frac} & $.50$ & $\mathbf{.58}$ & $\mathbf{.62}$ & $\mathbf{.64}$ & $\mathbf{.45}$ & $\mathbf{.52}$ & $\mathbf{.70}$ & $\mathbf{.76}$ & $\mathbf{.71}$ & $\mathbf{.36}$ \\
\texttt{ent\_start} & $\mathbf{.56}$ & $\mathbf{.64}$ & $\mathbf{.69}$ & $\mathbf{.73}$ & $\mathbf{.39}$ & $\mathbf{.60}$ & $\mathbf{.83}$ & $\mathbf{.87}$ & $\mathbf{.86}$ & $\mathbf{.24}$ \\
\texttt{ent\_steepest\_time} & $.50$ & $\mathbf{.52}$ & $.52$ & $\mathbf{.53}$ & $\mathbf{.48}$ & $.50$ & $\mathbf{.61}$ & $\mathbf{.61}$ & $\mathbf{.59}$ & $\mathbf{.43}$ \\
\multicolumn{11}{@{}l}{\textit{dynamics}} \\
\texttt{accept\_half\_time} & $\mathbf{.55}$ & $\mathbf{.63}$ & $\mathbf{.63}$ & $\mathbf{.69}$ & $\mathbf{.40}$ & $\mathbf{.59}$ & $\mathbf{.80}$ & $\mathbf{.83}$ & $\mathbf{.81}$ & $\mathbf{.27}$ \\
\texttt{flip\_rate} & $.49$ & $.50$ & $.49$ & $.52$ & $.51$ & $\mathbf{.46}$ & $\mathbf{.41}$ & $\mathbf{.45}$ & $\mathbf{.42}$ & $\mathbf{.56}$ \\
\texttt{late\_flip\_frac} & $\mathbf{.47}$ & $\mathbf{.54}$ & $\mathbf{.53}$ & $\mathbf{.54}$ & $.49$ & $\mathbf{.42}$ & $\mathbf{.34}$ & $\mathbf{.29}$ & $\mathbf{.30}$ & $\mathbf{.65}$ \\
\texttt{settle\_time} & $.50$ & $\mathbf{.58}$ & $\mathbf{.59}$ & $\mathbf{.65}$ & $\mathbf{.45}$ & $\mathbf{.48}$ & $\mathbf{.48}$ & $\mathbf{.47}$ & $\mathbf{.48}$ & $\mathbf{.52}$ \\
\texttt{settle\_time\_q90} & $.49$ & $\mathbf{.58}$ & $\mathbf{.55}$ & $\mathbf{.59}$ & $\mathbf{.47}$ & $\mathbf{.45}$ & $\mathbf{.38}$ & $\mathbf{.34}$ & $\mathbf{.35}$ & $\mathbf{.61}$ \\
\multicolumn{11}{@{}l}{\textit{position}} \\
\texttt{pos\_entropy\_std} & $.50$ & $\mathbf{.60}$ & $\mathbf{.55}$ & $\mathbf{.59}$ & $\mathbf{.46}$ & $\mathbf{.46}$ & $\mathbf{.66}$ & $\mathbf{.56}$ & $\mathbf{.58}$ & $\mathbf{.45}$ \\
\texttt{pos\_entropy\_top10} & $.50$ & $.50$ & $\mathbf{.46}$ & $\mathbf{.54}$ & $.51$ & $\mathbf{.46}$ & $\mathbf{.62}$ & $\mathbf{.53}$ & $\mathbf{.54}$ & $\mathbf{.47}$ \\
\bottomrule
\end{tabular}
\end{table}

LLaDA2.1 sits between the two, with \textsc{ent\_start} at $.73$ on \textsc{Task}.
It is also the only model whose signals track rarity at all: \textsc{DissimProg} at $+.15$, \textsc{DissimAvg}, \textsc{FlipCount} and \textsc{TrajEntropy} at $+.12$ and \textsc{TrajNll} at $-.12$ within corpus $\times$ length bin (\Cref{tab:rarity-signals}).
These are the largest $|\rho|$ in the catalog and they are still small.

\begin{table}[t]
\centering
\footnotesize
\setlength{\tabcolsep}{3pt}
\caption{\textbf{Gemma~4.}
Every signal of the catalog against each source of uncertainty (\textsc{Context}, \textsc{Aleatoric}, \textsc{Unresolved} and \textsc{Task}, abbreviated in the header), and \textsc{Control} against every labeled prompt at once.
The left half counts only pairs inside one corpus and one answer-length bin; the right half pools every pair. $\mathbf{Bold}$ marks an AUROC whose 95\% interval excludes chance.}
\label{tab:signals-gemma4}
\begin{tabular}{@{}lrrrrrrrrrr@{}}
\toprule
& \multicolumn{5}{c}{within corpus $\times$ length} & \multicolumn{5}{c}{pooled} \\
\cmidrule(lr){2-6}\cmidrule(l){7-11}
 & \textsc{Cont.} & \textsc{Aleat.} & \textsc{Unres.} & \textsc{Task} & \textsc{Ctrl.} & \textsc{Cont.} & \textsc{Aleat.} & \textsc{Unres.} & \textsc{Task} & \textsc{Ctrl.} \\
\midrule
\multicolumn{11}{@{}l}{\textit{from the literature}} \\
\texttt{commit\_nll} & $\mathbf{.46}$ & $\mathbf{.66}$ & $\mathbf{.75}$ & $\mathbf{.74}$ & $\mathbf{.39}$ & $\mathbf{.54}$ & $\mathbf{.77}$ & $\mathbf{.82}$ & $\mathbf{.78}$ & $\mathbf{.31}$ \\
\texttt{nfe} & $.51$ & $.50$ & $\mathbf{.51}$ & $\mathbf{.52}$ & $\mathbf{.49}$ & $\mathbf{.64}$ & $\mathbf{.87}$ & $\mathbf{.86}$ & $\mathbf{.86}$ & $\mathbf{.22}$ \\
\texttt{traj\_entropy} & $\mathbf{.45}$ & $\mathbf{.66}$ & $\mathbf{.75}$ & $\mathbf{.74}$ & $\mathbf{.39}$ & $\mathbf{.54}$ & $\mathbf{.76}$ & $\mathbf{.82}$ & $\mathbf{.78}$ & $\mathbf{.31}$ \\
\texttt{traj\_nll} & $\mathbf{.54}$ & $\mathbf{.34}$ & $\mathbf{.25}$ & $\mathbf{.26}$ & $\mathbf{.61}$ & $\mathbf{.46}$ & $\mathbf{.23}$ & $\mathbf{.18}$ & $\mathbf{.22}$ & $\mathbf{.69}$ \\
\multicolumn{11}{@{}l}{\textit{level}} \\
\texttt{traj\_renyi2} & $\mathbf{.46}$ & $\mathbf{.66}$ & $\mathbf{.75}$ & $\mathbf{.74}$ & $\mathbf{.39}$ & $\mathbf{.54}$ & $\mathbf{.77}$ & $\mathbf{.82}$ & $\mathbf{.79}$ & $\mathbf{.31}$ \\
\texttt{traj\_tail\_gap} & $\mathbf{.45}$ & $\mathbf{.65}$ & $\mathbf{.74}$ & $\mathbf{.74}$ & $\mathbf{.39}$ & $\mathbf{.53}$ & $\mathbf{.75}$ & $\mathbf{.80}$ & $\mathbf{.77}$ & $\mathbf{.32}$ \\
\multicolumn{11}{@{}l}{\textit{final state}} \\
\texttt{final\_entropy} & $\mathbf{.45}$ & $\mathbf{.66}$ & $\mathbf{.75}$ & $\mathbf{.74}$ & $\mathbf{.39}$ & $\mathbf{.54}$ & $\mathbf{.76}$ & $\mathbf{.82}$ & $\mathbf{.78}$ & $\mathbf{.31}$ \\
\texttt{final\_entropy\_q90} & $\mathbf{.46}$ & $\mathbf{.67}$ & $\mathbf{.74}$ & $\mathbf{.75}$ & $\mathbf{.38}$ & $\mathbf{.55}$ & $\mathbf{.79}$ & $\mathbf{.82}$ & $\mathbf{.80}$ & $\mathbf{.30}$ \\
\texttt{final\_nll\_max} & $.49$ & $\mathbf{.63}$ & $\mathbf{.61}$ & $\mathbf{.64}$ & $\mathbf{.43}$ & $\mathbf{.57}$ & $\mathbf{.78}$ & $\mathbf{.76}$ & $\mathbf{.77}$ & $\mathbf{.31}$ \\
\multicolumn{11}{@{}l}{\textit{position}} \\
\texttt{pos\_entropy\_std} & $\mathbf{.46}$ & $\mathbf{.68}$ & $\mathbf{.72}$ & $\mathbf{.74}$ & $\mathbf{.39}$ & $\mathbf{.52}$ & $\mathbf{.73}$ & $\mathbf{.74}$ & $\mathbf{.73}$ & $\mathbf{.35}$ \\
\texttt{pos\_entropy\_top10} & $\mathbf{.53}$ & $\mathbf{.41}$ & $\mathbf{.26}$ & $\mathbf{.31}$ & $\mathbf{.59}$ & $\mathbf{.42}$ & $\mathbf{.24}$ & $\mathbf{.14}$ & $\mathbf{.19}$ & $\mathbf{.72}$ \\
\bottomrule
\end{tabular}
\end{table}

\begin{table}[t]
\centering
\footnotesize
\setlength{\tabcolsep}{3pt}
\caption{\textbf{Qwen2.5.}
Every signal of the catalog against each source of uncertainty (\textsc{Context}, \textsc{Aleatoric}, \textsc{Unresolved} and \textsc{Task}, abbreviated in the header), and \textsc{Control} against every labeled prompt at once.
The left half counts only pairs inside one corpus and one answer-length bin; the right half pools every pair. $\mathbf{Bold}$ marks an AUROC whose 95\% interval excludes chance.}
\label{tab:signals-qwen25}
\begin{tabular}{@{}lrrrrrrrrrr@{}}
\toprule
& \multicolumn{5}{c}{within corpus $\times$ length} & \multicolumn{5}{c}{pooled} \\
\cmidrule(lr){2-6}\cmidrule(l){7-11}
 & \textsc{Cont.} & \textsc{Aleat.} & \textsc{Unres.} & \textsc{Task} & \textsc{Ctrl.} & \textsc{Cont.} & \textsc{Aleat.} & \textsc{Unres.} & \textsc{Task} & \textsc{Ctrl.} \\
\midrule
\multicolumn{11}{@{}l}{\textit{from the literature}} \\
\texttt{commit\_nll} & $.50$ & $\mathbf{.68}$ & $\mathbf{.69}$ & $\mathbf{.67}$ & $\mathbf{.42}$ & $\mathbf{.52}$ & $\mathbf{.79}$ & $\mathbf{.81}$ & $\mathbf{.74}$ & $\mathbf{.32}$ \\
\texttt{nfe} & $.51$ & $.51$ & $.52$ & $.52$ & $\mathbf{.49}$ & $\mathbf{.56}$ & $\mathbf{.81}$ & $\mathbf{.86}$ & $\mathbf{.82}$ & $\mathbf{.28}$ \\
\texttt{traj\_entropy} & $\mathbf{.49}$ & $\mathbf{.69}$ & $\mathbf{.68}$ & $\mathbf{.66}$ & $\mathbf{.42}$ & $.51$ & $\mathbf{.78}$ & $\mathbf{.79}$ & $\mathbf{.73}$ & $\mathbf{.33}$ \\
\texttt{traj\_nll} & $.50$ & $\mathbf{.32}$ & $\mathbf{.31}$ & $\mathbf{.33}$ & $\mathbf{.58}$ & $\mathbf{.48}$ & $\mathbf{.21}$ & $\mathbf{.19}$ & $\mathbf{.26}$ & $\mathbf{.68}$ \\
\multicolumn{11}{@{}l}{\textit{level}} \\
\texttt{traj\_renyi2} & $.49$ & $\mathbf{.68}$ & $\mathbf{.69}$ & $\mathbf{.67}$ & $\mathbf{.42}$ & $\mathbf{.51}$ & $\mathbf{.79}$ & $\mathbf{.81}$ & $\mathbf{.74}$ & $\mathbf{.32}$ \\
\texttt{traj\_tail\_gap} & $\mathbf{.47}$ & $\mathbf{.69}$ & $\mathbf{.64}$ & $\mathbf{.64}$ & $\mathbf{.44}$ & $.49$ & $\mathbf{.77}$ & $\mathbf{.74}$ & $\mathbf{.70}$ & $\mathbf{.36}$ \\
\multicolumn{11}{@{}l}{\textit{final state}} \\
\texttt{final\_entropy} & $\mathbf{.49}$ & $\mathbf{.69}$ & $\mathbf{.68}$ & $\mathbf{.66}$ & $\mathbf{.42}$ & $.51$ & $\mathbf{.78}$ & $\mathbf{.79}$ & $\mathbf{.73}$ & $\mathbf{.33}$ \\
\texttt{final\_entropy\_q90} & $\mathbf{.46}$ & $\mathbf{.69}$ & $\mathbf{.64}$ & $\mathbf{.64}$ & $\mathbf{.44}$ & $\mathbf{.48}$ & $\mathbf{.78}$ & $\mathbf{.75}$ & $\mathbf{.71}$ & $\mathbf{.35}$ \\
\texttt{final\_nll\_max} & $\mathbf{.46}$ & $\mathbf{.59}$ & $.51$ & $\mathbf{.55}$ & $.50$ & $\mathbf{.47}$ & $\mathbf{.71}$ & $\mathbf{.66}$ & $\mathbf{.68}$ & $\mathbf{.40}$ \\
\multicolumn{11}{@{}l}{\textit{position}} \\
\texttt{pos\_entropy\_std} & $\mathbf{.44}$ & $\mathbf{.65}$ & $\mathbf{.55}$ & $\mathbf{.59}$ & $\mathbf{.48}$ & $\mathbf{.45}$ & $\mathbf{.70}$ & $\mathbf{.62}$ & $\mathbf{.63}$ & $\mathbf{.43}$ \\
\texttt{pos\_entropy\_top10} & $\mathbf{.43}$ & $\mathbf{.38}$ & $\mathbf{.27}$ & $\mathbf{.37}$ & $\mathbf{.61}$ & $\mathbf{.41}$ & $\mathbf{.25}$ & $\mathbf{.13}$ & $\mathbf{.26}$ & $\mathbf{.71}$ \\
\bottomrule
\end{tabular}
\end{table}

\begin{table}[t]
\centering
\footnotesize
\setlength{\tabcolsep}{3pt}
\caption{\textbf{Ministral 3.}
Every signal of the catalog against each source of uncertainty (\textsc{Context}, \textsc{Aleatoric}, \textsc{Unresolved} and \textsc{Task}, abbreviated in the header), and \textsc{Control} against every labeled prompt at once.
The left half counts only pairs inside one corpus and one answer-length bin; the right half pools every pair. $\mathbf{Bold}$ marks an AUROC whose 95\% interval excludes chance.}
\label{tab:signals-ministral3}
\begin{tabular}{@{}lrrrrrrrrrr@{}}
\toprule
& \multicolumn{5}{c}{within corpus $\times$ length} & \multicolumn{5}{c}{pooled} \\
\cmidrule(lr){2-6}\cmidrule(l){7-11}
 & \textsc{Cont.} & \textsc{Aleat.} & \textsc{Unres.} & \textsc{Task} & \textsc{Ctrl.} & \textsc{Cont.} & \textsc{Aleat.} & \textsc{Unres.} & \textsc{Task} & \textsc{Ctrl.} \\
\midrule
\multicolumn{11}{@{}l}{\textit{from the literature}} \\
\texttt{commit\_nll} & $\mathbf{.52}$ & $\mathbf{.65}$ & $\mathbf{.66}$ & $\mathbf{.70}$ & $\mathbf{.40}$ & $\mathbf{.53}$ & $\mathbf{.64}$ & $\mathbf{.61}$ & $\mathbf{.65}$ & $\mathbf{.41}$ \\
\texttt{nfe} & $.51$ & $\mathbf{.51}$ & $\mathbf{.52}$ & $\mathbf{.53}$ & $\mathbf{.49}$ & $\mathbf{.57}$ & $\mathbf{.87}$ & $\mathbf{.88}$ & $\mathbf{.87}$ & $\mathbf{.24}$ \\
\texttt{traj\_entropy} & $\mathbf{.52}$ & $\mathbf{.66}$ & $\mathbf{.65}$ & $\mathbf{.71}$ & $\mathbf{.40}$ & $\mathbf{.52}$ & $\mathbf{.65}$ & $\mathbf{.61}$ & $\mathbf{.65}$ & $\mathbf{.41}$ \\
\texttt{traj\_nll} & $\mathbf{.48}$ & $\mathbf{.35}$ & $\mathbf{.34}$ & $\mathbf{.30}$ & $\mathbf{.60}$ & $\mathbf{.47}$ & $\mathbf{.36}$ & $\mathbf{.39}$ & $\mathbf{.35}$ & $\mathbf{.59}$ \\
\multicolumn{11}{@{}l}{\textit{level}} \\
\texttt{traj\_renyi2} & $\mathbf{.52}$ & $\mathbf{.65}$ & $\mathbf{.66}$ & $\mathbf{.71}$ & $\mathbf{.40}$ & $\mathbf{.53}$ & $\mathbf{.64}$ & $\mathbf{.61}$ & $\mathbf{.65}$ & $\mathbf{.41}$ \\
\texttt{traj\_tail\_gap} & $\mathbf{.52}$ & $\mathbf{.66}$ & $\mathbf{.65}$ & $\mathbf{.72}$ & $\mathbf{.40}$ & $\mathbf{.52}$ & $\mathbf{.66}$ & $\mathbf{.59}$ & $\mathbf{.66}$ & $\mathbf{.41}$ \\
\multicolumn{11}{@{}l}{\textit{final state}} \\
\texttt{final\_entropy} & $\mathbf{.52}$ & $\mathbf{.66}$ & $\mathbf{.65}$ & $\mathbf{.71}$ & $\mathbf{.40}$ & $\mathbf{.52}$ & $\mathbf{.65}$ & $\mathbf{.61}$ & $\mathbf{.65}$ & $\mathbf{.41}$ \\
\texttt{final\_entropy\_q90} & $\mathbf{.52}$ & $\mathbf{.68}$ & $\mathbf{.63}$ & $\mathbf{.72}$ & $\mathbf{.40}$ & $\mathbf{.52}$ & $\mathbf{.71}$ & $\mathbf{.64}$ & $\mathbf{.70}$ & $\mathbf{.38}$ \\
\texttt{final\_nll\_max} & $\mathbf{.51}$ & $\mathbf{.63}$ & $\mathbf{.59}$ & $\mathbf{.68}$ & $\mathbf{.42}$ & $\mathbf{.52}$ & $\mathbf{.72}$ & $\mathbf{.68}$ & $\mathbf{.73}$ & $\mathbf{.36}$ \\
\multicolumn{11}{@{}l}{\textit{position}} \\
\texttt{pos\_entropy\_std} & $\mathbf{.52}$ & $\mathbf{.67}$ & $\mathbf{.62}$ & $\mathbf{.71}$ & $\mathbf{.40}$ & $.51$ & $\mathbf{.67}$ & $\mathbf{.59}$ & $\mathbf{.67}$ & $\mathbf{.41}$ \\
\texttt{pos\_entropy\_top10} & $\mathbf{.48}$ & $\mathbf{.46}$ & $\mathbf{.35}$ & $\mathbf{.43}$ & $\mathbf{.56}$ & $\mathbf{.46}$ & $\mathbf{.46}$ & $\mathbf{.35}$ & $\mathbf{.44}$ & $\mathbf{.57}$ \\
\bottomrule
\end{tabular}
\end{table}

The three tables of the AR--LLMs share a different structure compared to the dLLMs.
As they have one posterior per position, the signals \textsc{commit\_nll}, \textsc{traj\_entropy}, \textsc{traj\_renyi2} and \textsc{final\_entropy} are monotone transforms of the same quantity, and their AUROCs agree to
within $0.017$ in every column of all three tables.
Thus, the 11 signals of an AR--LLM measure roughly four independent quantities.

\clearpage
\subsection{Temporal signature}
\label{app:tau}

The tables above read each signal as one number per generation.
The figures below unroll the same generations along $\tau$.
For every prompt with a source we subtract the mean curve of the \src{CONTROL} prompts in the same corpus and the same answer-length bin.
Accordingly, a non-zero value is the addition of the source after the two confounders of \Cref{app:control} are held fixed, and the \src{CONTROL} baseline is flat at zero by construction.
The curves are averaged over prompts and the bands are 95\% intervals of that mean.
Because the models' block schedules differ, each position's active window is rescaled to $\tau \in [0,1]$.
As a result, $\tau=0$ is the step a position first receives a posterior and $\tau=1$ the step it freezes.
The entropy panel is normalized by $\mathcal{H}(0)$.
Overall, the label \textsc{Task} departs furthest from the \src{CONTROL} baseline, followed by the label \textsc{Unresolved}, then label \textsc{Aleatoric}, and with label \textsc{Context} closest to zero.

DiffusionGemma (\Cref{fig:tau-dgemma}) separates the signals in the middle of the trajectory.
The \textsc{Task} label peaks at $+0.069$ in relative entropy at $\tau = 0.40$, at $-0.042$ in held share at $\tau = 0.55$, and at $+0.237$ nats in the commit surprisal at $\tau = 0.35$.
The output distribution therefore contains almost no source information, which is why \textsc{final\_entropy} sits at $.45$ to $.53$ in \Cref{tab:signals-dgemma} while the shape signals reach $.73$.

\begin{figure}[t]
  \centering
  \begin{subfigure}{0.32\textwidth}
    \includegraphics[width=\linewidth]{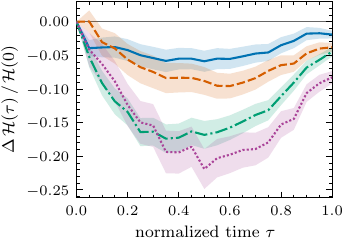}
    \caption{entropy}\label{fig:tau-dream-entropy}
  \end{subfigure}\hfill
  \begin{subfigure}{0.32\textwidth}
    \includegraphics[width=\linewidth]{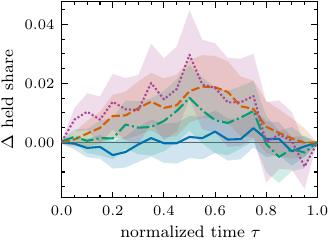}
    \caption{held}\label{fig:tau-dream-held}
  \end{subfigure}\hfill
  \begin{subfigure}{0.32\textwidth}
    \includegraphics[width=\linewidth]{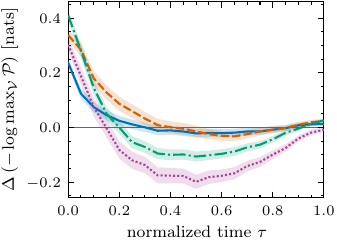}
    \caption{nll}\label{fig:tau-dream-nll}
  \end{subfigure}\hfill
  \includegraphics[width=0.7\textwidth]{figures/tau_legend.pdf}
  \caption{\textbf{Dream.} Departure from the \src{CONTROL} prompts of the same corpus and
    answer length, over normalized denoising time $\tau$.
    Bands are 95\% intervals.}
  \label{fig:tau-dream}
\end{figure}

Dream (\Cref{fig:tau-dream}) departs in the opposite direction and at the opposite end.
Its relative entropy falls to $-0.219$ for the label \textsc{Task} at $\tau = 0.50$, and its commit surprisal is largest at $\tau = 0$ ($+0.410$ nats for label \textsc{Unresolved}).
Dream's separation is thus concentrated in the initial posterior, which is the trajectory-level explanation for \textsc{ent\_start} being the one signal of \Cref{tab:signals-dream} that leaves chance.
Its held panel barely moves ($\le +0.03$) and hence the reveal order is almost a random schedule without source information.

\begin{figure}[h]
  \centering
  \begin{subfigure}{0.32\textwidth}
    \includegraphics[width=\linewidth]{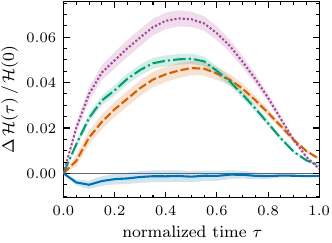}
    \caption{entropy}\label{fig:tau-nemotron-entropy}
  \end{subfigure}\hfill
  \begin{subfigure}{0.32\textwidth}
    \includegraphics[width=\linewidth]{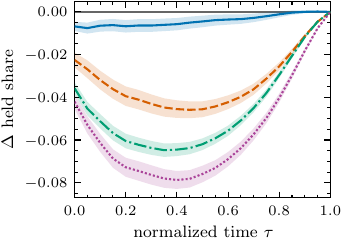}
    \caption{held}\label{fig:tau-nemotron-held}
  \end{subfigure}\hfill
  \begin{subfigure}{0.32\textwidth}
    \includegraphics[width=\linewidth]{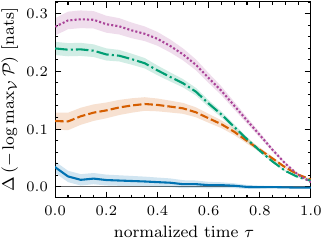}
    \caption{nll}\label{fig:tau-nemotron-nll}
  \end{subfigure}\hfill
  \includegraphics[width=0.7\textwidth]{figures/tau_legend.pdf}
  \caption{\textbf{Nemotron.} Departure from the \src{CONTROL} prompts of the same corpus and answer length, over normalized denoising time $\tau$.
  Bands are 95\% intervals.}
  \label{fig:tau-nemotron}
\end{figure}

For Nemotron (\Cref{fig:tau-nemotron}), the departure of $+0.068$ in relative entropy at $\tau = 0.45$, and the departure of $-0.079$ in held share at $\tau = 0.40$, and the departure of $+0.290$ nats in commit surprisal at $\tau = 0.10$ demonstrate the largest effects of the four dLLMs.
The prompts labeled with \textsc{Context} are the exception being flat on all three panels ($|\Delta| \le 0.034$).
This displays the curve-level form of the flattest \textsc{Context} column in the catalog (\Cref{tab:signals-nemotron} with no signal above $.53$).

\begin{figure}[h]
  \centering
  \begin{subfigure}{0.32\textwidth}
    \includegraphics[width=\linewidth]{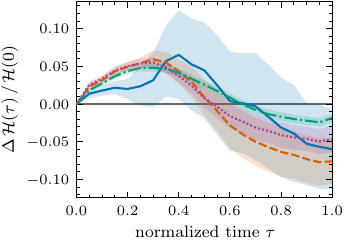}
    \caption{entropy}\label{fig:tau-llada21-entropy}
  \end{subfigure}\hfill
  \begin{subfigure}{0.32\textwidth}
    \includegraphics[width=\linewidth]{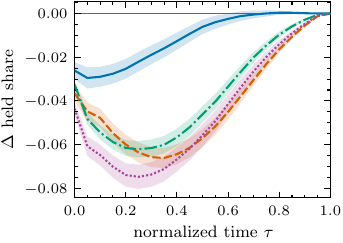}
    \caption{held}\label{fig:tau-llada21-held}
  \end{subfigure}\hfill
  \begin{subfigure}{0.32\textwidth}
    \includegraphics[width=\linewidth]{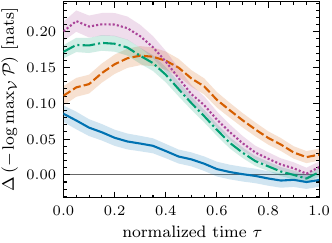}
    \caption{nll}\label{fig:tau-llada21-nll}
  \end{subfigure}\hfill
  \includegraphics[width=0.7\textwidth]{figures/tau_legend.pdf}
  \caption{\textbf{LLaDA2.1.} Departure from the \src{CONTROL} prompts of the same corpus and
    answer length, over normalized denoising time $\tau$.
    Bands are 95\% intervals.}
  \label{fig:tau-llada21}
\end{figure}

The dLLM LLaDA2.1 (\Cref{fig:tau-llada21}) raises all four sources of uncertainty together to about $+0.05$ by $\tau \approx 0.3$ and drops them below zero thereafter.
Its entropy panel separates the labeled prompts from the \src{CONTROL} ones. It does not separate the sources from each other.
The held and commit figures follow Nemotron's shape at roughly two thirds the amplitude ($-0.075$ and $+0.215$ for the labeled prompts of \textsc{Task}).

\clearpage
\subsection{Control for answer length}
\label{app:length-control}

Answer length is the strongest confounder in SOUL.
Prompts with a source are answered at several times the length of \src{CONTROL} prompts by every model (\Cref{tab:answer-length}), and about half of the \src{Task}, \src{Unresolved} and \src{Aleatoric} answers reach the 512-token limit on DiffusionGemma, Gemma~4, Nemotron and Ministral~3.
\Cref{tab:prf-multiclass-length} displays the classification task of \Cref{tab:prf-multiclass} with a classifier that sees only the answer length.

Length alone reaches an F1 of 0.25 to 0.34 across the five classes, above the random baseline of 0.20 and below every signal classifier.
In other words, the source of uncertainty is visible in the trajectory (\Cref{sec:rq2}) beyond what the length of the answer reveals, most clearly for \src{Unresolved} and \src{Task}, and least for \src{CONTROL} and, on three models, \src{Aleatoric}.

\begin{table}[h]
\centering\footnotesize
\setlength{\tabcolsep}{4pt}
\caption{\textbf{Classification of the source of uncertainty from answer length alone.}
This is the baseline of \Cref{tab:prf-multiclass} with a classifier that solely sees the answer length.
The baseline displays what the confound of \Cref{app:control} achieves unaided. Within a block and column, \textbf{bold} marks the higher value. Gray values mark the standard deviation over folds.}
\label{tab:prf-multiclass-length}
\begin{tabular}{@{}lcccccc@{}}
\toprule
 & \multicolumn{5}{c}{\textbf{F1 per class}} & \textbf{overall} \\
\cmidrule(lr){2-6}\cmidrule(l){7-7}
 & \src{TASK} & \src{CONT.} & \src{UNRES.} & \src{ALEAT.} & \src{CTRL.} & F1 \\
\midrule
DiffusionGemma & \auc{.20}{.02} & \auc{.36}{.01} & \auc{.09}{.02} & \auc{.40}{.01} & \auc{.63}{.01} & \aucb{.34}{.01} \\
\textit{Gemma 4} (AR) & \auc{.21}{.01} & \aucb{.37}{.03} & \auc{.00}{.00} & \aucb{.42}{.00} & \aucb{.65}{.01} & \auc{.33}{.01} \\
\midrule
Dream & \aucb{.27}{.01} & \auc{.20}{.03} & \auc{.21}{.01} & \auc{.21}{.03} & \auc{.56}{.03} & \auc{.29}{.01} \\
\textit{Qwen2.5} (AR) & \auc{.07}{.03} & \auc{.23}{.01} & \auc{.32}{.02} & \auc{.21}{.02} & \auc{.63}{.01} & \auc{.29}{.01} \\
\midrule
Nemotron & \auc{.07}{.02} & \auc{.19}{.03} & \aucb{.33}{.01} & \auc{.06}{.01} & \auc{.60}{.02} & \auc{.25}{.00} \\
\textit{Ministral 3} (AR) & \auc{.10}{.03} & \auc{.28}{.01} & \auc{.19}{.04} & \auc{.40}{.01} & \auc{.63}{.01} & \auc{.32}{.00} \\
\midrule
LLaDA2.1 & \auc{.17}{.02} & \auc{.24}{.01} & \auc{.23}{.01} & \auc{.31}{.02} & \auc{.61}{.01} & \auc{.31}{.01} \\
\bottomrule
\end{tabular}
\end{table}

\clearpage
\subsection{Confusion matrices}
\label{app:confusion}

\Cref{app-tab:confusion-signals,app-tab:confusion-probe} give the confusion matrices behind rows (a) and (b) of \Cref{tab:prf-multiclass}.
Two confusions account for most of the error.
\src{Task} prompts are assigned to \src{Unresolved} or \src{Aleatoric}, and \src{Context} prompts are assigned to \src{CONTROL}, which is the confusion that \Cref{sec:discussion} describes: a confident guess looks like a \src{CONTROL} prompt.

\begin{table}[h]
\centering\footnotesize
\setlength{\tabcolsep}{4pt}
\caption{\textbf{Confusion matrices of the classification task with the signals.}
Predictions are the argmax of the out-of-fold probabilities, pooled over corpora and answer lengths.
Entries are row percentages; n is the number of prompts per true class.
}
\label{app-tab:confusion-signals}
\begin{tabular}{@{}llrrrrrr@{}}
\toprule
 & & \multicolumn{5}{c}{\textbf{predicted}} & \\
\cmidrule(lr){3-7}
 & true & \src{TASK} & \src{CONT.} & \src{UNRES.} & \src{ALEAT.} & \src{CTRL.} & $n$ \\
\midrule
\multirow{5}{*}{DiffusionGemma} & \src{TASK} & $\mathbf{47}$ & $7$ & $21$ & $22$ & $3$ & 1,295 \\
 & \src{CONT.} & $8$ & $\mathbf{49}$ & $12$ & $10$ & $21$ & 3,134 \\
 & \src{UNRES.} & $19$ & $11$ & $\mathbf{51}$ & $15$ & $5$ & 1,626 \\
 & \src{ALEAT.} & $16$ & $8$ & $18$ & $\mathbf{52}$ & $6$ & 1,882 \\
 & \src{CTRL.} & $6$ & $26$ & $9$ & $7$ & $\mathbf{53}$ & 8,171 \\
\cmidrule(l){2-7}
\multirow{5}{*}{Gemma 4 (AR)} & \src{TASK} & $\mathbf{23}$ & $10$ & $33$ & $30$ & $4$ & 1,295 \\
 & \src{CONT.} & $6$ & $\mathbf{52}$ & $8$ & $10$ & $24$ & 3,134 \\
 & \src{UNRES.} & $15$ & $7$ & $\mathbf{55}$ & $17$ & $5$ & 1,626 \\
 & \src{ALEAT.} & $16$ & $8$ & $22$ & $\mathbf{48}$ & $7$ & 1,882 \\
 & \src{CTRL.} & $5$ & $27$ & $9$ & $7$ & $\mathbf{53}$ & 8,171 \\
\midrule
\multirow{5}{*}{Dream} & \src{TASK} & $\mathbf{36}$ & $12$ & $16$ & $18$ & $19$ & 1,295 \\
 & \src{CONT.} & $7$ & $\mathbf{32}$ & $16$ & $10$ & $35$ & 3,134 \\
 & \src{UNRES.} & $11$ & $17$ & $\mathbf{49}$ & $15$ & $9$ & 1,626 \\
 & \src{ALEAT.} & $13$ & $12$ & $20$ & $\mathbf{38}$ & $17$ & 1,882 \\
 & \src{CTRL.} & $4$ & $18$ & $7$ & $8$ & $\mathbf{63}$ & 8,171 \\
\cmidrule(l){2-7}
\multirow{5}{*}{Qwen2.5 (AR)} & \src{TASK} & $\mathbf{31}$ & $10$ & $26$ & $21$ & $11$ & 1,295 \\
 & \src{CONT.} & $10$ & $\mathbf{34}$ & $14$ & $5$ & $37$ & 3,134 \\
 & \src{UNRES.} & $11$ & $7$ & $\mathbf{65}$ & $13$ & $4$ & 1,626 \\
 & \src{ALEAT.} & $17$ & $3$ & $27$ & $\mathbf{37}$ & $16$ & 1,882 \\
 & \src{CTRL.} & $8$ & $19$ & $11$ & $5$ & $\mathbf{58}$ & 8,171 \\
\midrule
\multirow{5}{*}{Nemotron} & \src{TASK} & $\mathbf{54}$ & $7$ & $21$ & $15$ & $4$ & 1,295 \\
 & \src{CONT.} & $7$ & $\mathbf{39}$ & $11$ & $9$ & $34$ & 3,134 \\
 & \src{UNRES.} & $14$ & $7$ & $\mathbf{63}$ & $13$ & $2$ & 1,626 \\
 & \src{ALEAT.} & $22$ & $7$ & $21$ & $\mathbf{44}$ & $7$ & 1,882 \\
 & \src{CTRL.} & $4$ & $27$ & $6$ & $6$ & $\mathbf{56}$ & 8,171 \\
\cmidrule(l){2-7}
\multirow{5}{*}{Ministral 3 (AR)} & \src{TASK} & $\mathbf{22}$ & $7$ & $31$ & $32$ & $9$ & 1,295 \\
 & \src{CONT.} & $5$ & $\mathbf{27}$ & $13$ & $7$ & $48$ & 3,134 \\
 & \src{UNRES.} & $15$ & $7$ & $\mathbf{61}$ & $12$ & $5$ & 1,626 \\
 & \src{ALEAT.} & $17$ & $5$ & $25$ & $\mathbf{43}$ & $9$ & 1,882 \\
 & \src{CTRL.} & $4$ & $19$ & $9$ & $5$ & $\mathbf{63}$ & 8,171 \\
\midrule
\multirow{5}{*}{LLaDA2.1} & \src{TASK} & $\mathbf{38}$ & $11$ & $28$ & $21$ & $3$ & 1,295 \\
 & \src{CONT.} & $10$ & $\mathbf{36}$ & $12$ & $11$ & $30$ & 3,134 \\
 & \src{UNRES.} & $21$ & $8$ & $\mathbf{51}$ & $18$ & $2$ & 1,626 \\
 & \src{ALEAT.} & $16$ & $7$ & $19$ & $\mathbf{52}$ & $6$ & 1,882 \\
 & \src{CTRL.} & $6$ & $25$ & $7$ & $9$ & $\mathbf{53}$ & 8,171 \\
\bottomrule
\end{tabular}
\end{table}
\begin{table}[t]
\centering\footnotesize
\setlength{\tabcolsep}{4pt}
\caption{\textbf{Confusion matrices of the classification task with the probe.}
Predictions are the argmax of the out-of-fold probabilities, pooled over corpora and answer lengths.
Entries are row percentages; n is the number of prompts per true class.}
\label{app-tab:confusion-probe}
\begin{tabular}{@{}llrrrrrr@{}}
\toprule
 & & \multicolumn{5}{c}{\textbf{predicted}} & \\
\cmidrule(lr){3-7}
 & true & \src{TASK} & \src{CONT.} & \src{UNRES.} & \src{ALEAT.} & \src{CTRL.} & $n$ \\
\midrule
\multirow{5}{*}{DiffusionGemma} & \src{TASK} & $\mathbf{40}$ & $11$ & $23$ & $24$ & $3$ & 1,295 \\
 & \src{CONT.} & $5$ & $\mathbf{56}$ & $10$ & $8$ & $20$ & 3,134 \\
 & \src{UNRES.} & $12$ & $10$ & $\mathbf{62}$ & $13$ & $3$ & 1,626 \\
 & \src{ALEAT.} & $11$ & $7$ & $18$ & $\mathbf{58}$ & $6$ & 1,882 \\
 & \src{CTRL.} & $4$ & $29$ & $9$ & $5$ & $\mathbf{52}$ & 8,171 \\
\cmidrule(l){2-7}
\multirow{5}{*}{Gemma 4 (AR)} & \src{TASK} & $\mathbf{36}$ & $14$ & $30$ & $17$ & $3$ & 1,295 \\
 & \src{CONT.} & $5$ & $\mathbf{58}$ & $6$ & $9$ & $22$ & 3,134 \\
 & \src{UNRES.} & $17$ & $10$ & $\mathbf{52}$ & $17$ & $4$ & 1,626 \\
 & \src{ALEAT.} & $21$ & $13$ & $35$ & $\mathbf{27}$ & $5$ & 1,882 \\
 & \src{CTRL.} & $4$ & $31$ & $8$ & $7$ & $\mathbf{51}$ & 8,171 \\
\midrule
\multirow{5}{*}{Dream} & \src{TASK} & $\mathbf{46}$ & $8$ & $17$ & $18$ & $11$ & 1,295 \\
 & \src{CONT.} & $11$ & $\mathbf{30}$ & $21$ & $10$ & $28$ & 3,134 \\
 & \src{UNRES.} & $14$ & $11$ & $\mathbf{58}$ & $13$ & $4$ & 1,626 \\
 & \src{ALEAT.} & $20$ & $9$ & $24$ & $\mathbf{38}$ & $9$ & 1,882 \\
 & \src{CTRL.} & $9$ & $19$ & $7$ & $10$ & $\mathbf{55}$ & 8,171 \\
\cmidrule(l){2-7}
\multirow{5}{*}{Qwen2.5 (AR)} & \src{TASK} & $\mathbf{37}$ & $13$ & $24$ & $20$ & $6$ & 1,295 \\
 & \src{CONT.} & $15$ & $\mathbf{39}$ & $12$ & $5$ & $29$ & 3,134 \\
 & \src{UNRES.} & $18$ & $7$ & $\mathbf{56}$ & $16$ & $3$ & 1,626 \\
 & \src{ALEAT.} & $16$ & $6$ & $28$ & $\mathbf{38}$ & $12$ & 1,882 \\
 & \src{CTRL.} & $11$ & $22$ & $9$ & $5$ & $\mathbf{52}$ & 8,171 \\
\midrule
\multirow{5}{*}{Nemotron} & \src{TASK} & $\mathbf{64}$ & $4$ & $13$ & $16$ & $4$ & 1,295 \\
 & \src{CONT.} & $5$ & $\mathbf{37}$ & $12$ & $10$ & $36$ & 3,134 \\
 & \src{UNRES.} & $16$ & $6$ & $\mathbf{60}$ & $15$ & $3$ & 1,626 \\
 & \src{ALEAT.} & $21$ & $4$ & $19$ & $\mathbf{47}$ & $9$ & 1,882 \\
 & \src{CTRL.} & $4$ & $22$ & $8$ & $9$ & $\mathbf{57}$ & 8,171 \\
\cmidrule(l){2-7}
\multirow{5}{*}{Ministral 3 (AR)} & \src{TASK} & $\mathbf{32}$ & $9$ & $29$ & $24$ & $5$ & 1,295 \\
 & \src{CONT.} & $9$ & $\mathbf{39}$ & $15$ & $7$ & $30$ & 3,134 \\
 & \src{UNRES.} & $13$ & $7$ & $\mathbf{60}$ & $16$ & $3$ & 1,626 \\
 & \src{ALEAT.} & $20$ & $5$ & $31$ & $\mathbf{37}$ & $7$ & 1,882 \\
 & \src{CTRL.} & $5$ & $24$ & $11$ & $6$ & $\mathbf{53}$ & 8,171 \\
\midrule
\multirow{5}{*}{LLaDA2.1} & \src{TASK} & $\mathbf{40}$ & $11$ & $25$ & $21$ & $3$ & 1,295 \\
 & \src{CONT.} & $11$ & $\mathbf{38}$ & $11$ & $10$ & $30$ & 3,134 \\
 & \src{UNRES.} & $17$ & $10$ & $\mathbf{52}$ & $19$ & $2$ & 1,626 \\
 & \src{ALEAT.} & $13$ & $6$ & $17$ & $\mathbf{54}$ & $10$ & 1,882 \\
 & \src{CTRL.} & $6$ & $23$ & $8$ & $9$ & $\mathbf{54}$ & 8,171 \\
\bottomrule
\end{tabular}
\end{table}

\clearpage
\subsection{Ablation Study: Final Posterior Baseline for dLLMs}
\label{app:basline-ablation}

Removing the time axis inside the same dLLM drops the overall F1 from .46 to .31 (DiffusionGemma), .42 to .35 (Dream), .47 to .29 (Nemotron) and .42 to .31 (LLaDA2.1).
Nemotron's final posterior fails on \src{CONTROL} (.21), which drives its overall .29.
This comparison keeps architecture, pretraining and scale fixed and hence isolates what the denoising steps contribute.
The cross‑architecture pairs of \cref{sec:rq2} support this result but cannot establish it alone.

\begin{table}[h]
\centering\footnotesize
\setlength{\tabcolsep}{3pt}
\caption{\textbf{Final posterior baseline.}
The classification of \Cref{tab:prf-multiclass} for dLLMs compared with the \emph{final posterior}, which gives the classifier only the distribution each token was drawn from.
The gap from \emph{signals} is what the time axis contributes inside the dLLMs.
Every number here is pooled over corpora and answer lengths, because a threshold cannot be applied inside a bin, so these values include the confound of \Cref{app:length-control}.
Within a block and column, \textbf{bold} marks the highest value. Gray values mark the standard deviation over folds.}
\label{tab:prf-multiclass-ablation}
\begin{tabular}{@{}llcccccc@{}}
\toprule
 & & \multicolumn{5}{c}{\textbf{F1 per class}} & \textbf{overall} \\
\cmidrule(lr){3-7}\cmidrule(l){8-8}
 & & \src{TASK} & \src{CONT.} & \src{UNRES.} & \src{ALEAT.} & \src{CTRL.} & F1 \\
\midrule
\multirow{3}{*}{DiffusionGemma} & Signals & \aucb{.38}{.02} & \auc{.43}{.01} & \auc{.40}{.01} & \auc{.46}{.03} & \auc{.64}{.01} & \auc{.46}{.01} \\
 & Probe & \auc{.37}{.04} & \aucb{.46}{.02} & \aucb{.47}{.03} & \aucb{.52}{.01} & \auc{.64}{.03} & \aucb{.49}{.02} \\
 & Final posterior & \auc{.19}{.01} & \auc{.27}{.02} & \auc{.22}{.01} & \auc{.23}{.01} & \aucb{.65}{.01} & \auc{.31}{.00} \\
\midrule
\multirow{3}{*}{Dream} & Signals & \aucb{.34}{.02} & \aucb{.32}{.03} & \auc{.39}{.02} & \aucb{.35}{.02} & \aucb{.68}{.01} & \aucb{.42}{.01} \\
 & Probe & \auc{.34}{.01} & \auc{.31}{.03} & \aucb{.42}{.02} & \auc{.35}{.03} & \auc{.65}{.03} & \auc{.41}{.01} \\
 & Final posterior & \auc{.28}{.02} & \auc{.20}{.02} & \auc{.36}{.01} & \auc{.28}{.01} & \auc{.62}{.01} & \auc{.35}{.01} \\
\midrule
\multirow{3}{*}{Nemotron} & Signals & \auc{.44}{.03} & \auc{.36}{.02} & \aucb{.49}{.01} & \aucb{.42}{.02} & \auc{.65}{.01} & \auc{.47}{.01} \\
 & Probe & \aucb{.50}{.03} & \aucb{.36}{.06} & \auc{.47}{.03} & \auc{.42}{.03} & \aucb{.65}{.05} & \aucb{.48}{.01} \\
 & Final posterior & \auc{.27}{.01} & \auc{.33}{.01} & \auc{.31}{.03} & \auc{.32}{.02} & \auc{.21}{.02} & \auc{.29}{.01} \\
\midrule
\multirow{3}{*}{LLaDA2.1} & Signals & \auc{.31}{.02} & \auc{.34}{.01} & \auc{.40}{.02} & \auc{.43}{.01} & \auc{.64}{.02} & \auc{.42}{.01} \\
 & Probe & \aucb{.32}{.04} & \aucb{.36}{.02} & \aucb{.41}{.03} & \aucb{.45}{.01} & \aucb{.64}{.03} & \aucb{.44}{.00} \\
 & Final posterior & \auc{.18}{.02} & \auc{.27}{.01} & \auc{.28}{.01} & \auc{.30}{.03} & \auc{.55}{.01} & \auc{.31}{.01} \\
\bottomrule
\end{tabular}
\end{table}

\begin{revblock}
\subsection{Corpus and length baselines}
\label{app:confounds}

\Cref{tab:baselines} gives the baselines of \Cref{sec:robustness} in full.
Every classifier follows the protocol of \Cref{tab:prf-multiclass}, with five-fold cross-validation, the best of the three classifiers of \Cref{app:fiveway} and all 16,108 five-way prompts.
Corpus, length or NFE alone reach an F1 of 0.25 to 0.34, and adding the trajectory signals to corpus and length raises F1 by 0.10 to 0.16.
In the leave-one-corpus-out evaluation, every corpus with labeled prompts is held out once.
The signals stay near length only on AmbigQA, whose labeled prompts are almost all \src{CONTEXT}, the source the trajectory reveals least (\Cref{sec:discussion}).

\begin{table}[h]
\centering\footnotesize
\setlength{\tabcolsep}{4pt}
\caption{\textbf{Corpus and answer length.}
Top: F1 across the five classes under the protocol of \Cref{tab:prf-multiclass}, for classifiers on the confounders, on the trajectory signals and on both; the last block uses the balanced authored set only. NFE is constant for Dream.
Bottom: trained without one corpus, AUROC within length bins on that corpus, averaged over the four dLLMs. SimpleQA and HaluEval have almost no labels (\Cref{tab:soul}) and are not held out.
\textbf{Bold} marks the best value within a block.}
\label{tab:baselines}
\begin{tabular}{@{}llcccc@{}}
\toprule
 & Features & DGemma & Dream & Nemotron & LLaDA2.1 \\
\midrule
\multirow{4}{*}{single} & Corpus only & .32 & .32 & .32 & .32 \\
 & Length only & .34 & .29 & .25 & .31 \\
 & NFE only & .34 & -- & .32 & .29 \\
 & Trajectory (\Cref{tab:prf-multiclass}) & \textbf{.46} & \textbf{.42} & \textbf{.47} & \textbf{.42} \\
\midrule
\multirow{2}{*}{combined} & Corpus and length & .40 & .39 & .37 & .39 \\
 & Trajectory, corpus and length & \textbf{.54} & \textbf{.49} & \textbf{.53} & \textbf{.50} \\
\midrule
\multirow{2}{*}{authored} & Length only & .35 & .31 & .27 & .33 \\
 & Trajectory & \textbf{.54} & \textbf{.45} & \textbf{.54} & \textbf{.49} \\
\bottomrule
\end{tabular}

\medskip
\begin{tabular}{@{}lccccccc@{}}
\toprule
Held-out corpus & AmbigQA & CLAMBER & KUQ & PopQA & WildChat & Authored & Mean \\
\midrule
Length only & .50 & .51 & .51 & .54 & .51 & .53 & .52 \\
Trajectory & \textbf{.53} & \textbf{.63} & \textbf{.67} & \textbf{.59} & \textbf{.68} & \textbf{.68} & \textbf{.65} \\
\bottomrule
\end{tabular}
\end{table}

\subsection{Probe capacity}
\label{app:probe-capacity}

The probe of \Cref{sec:probe} has 5,797 parameters.
To test whether a larger probe recovers what the signals miss, we widen its two convolutional blocks from 16 and 32 channels up to 128 and 256 and train each probe under the protocol of \Cref{tab:prf-multiclass}.
The largest probe has 304,389 parameters, about fifty times the original, yet F1 changes by at most 0.02, and no probe exceeds the signals by more than 0.05 (\Cref{tab:probe-capacity}).
The limit therefore lies in the information in the trajectory and not in the capacity of the probe.

\begin{table}[h]
\centering\footnotesize
\caption{\textbf{Probe capacity.} F1 across the five classes under the protocol of \Cref{tab:prf-multiclass}, mean $\pm$ standard deviation over folds, for the signals (row (a)) and probes of increasing width. The smallest probe is the one of \Cref{sec:probe}, retrained.}
\label{tab:probe-capacity}
\begin{tabular}{@{}lrcccc@{}}
\toprule
Channels & Parameters & DiffusionGemma & Dream & Nemotron & LLaDA2.1 \\
\midrule
Signals & -- & \auc{.46}{.01} & \auc{.42}{.01} & \auc{.47}{.01} & \auc{.42}{.01} \\
16, 32 & 5,797 & \auc{.49}{.01} & \auc{.41}{.01} & \auc{.49}{.01} & \auc{.44}{.01} \\
32, 64 & 20,805 & \auc{.51}{.01} & \auc{.42}{.01} & \auc{.49}{.00} & \auc{.44}{.01} \\
64, 128 & 78,469 & \auc{.51}{.02} & \auc{.42}{.01} & \auc{.49}{.02} & \auc{.46}{.01} \\
128, 256 & 304,389 & \auc{.50}{.02} & \auc{.43}{.01} & \auc{.48}{.01} & \auc{.44}{.01} \\
\bottomrule
\end{tabular}
\end{table}

\subsection{Prompts with several sources}
\label{app:multisource}

The five-way task excludes the 73 prompts with two sources of uncertainty (\Cref{app:fiveway}).
To score them, we train one binary classifier head per source on the signals, so that every prompt receives one probability per source, and compute each head's AUROC against \src{CONTROL} prompts, pooled over corpus and length.
On the two-source prompts, the \src{ALEATORIC} head reaches an AUROC of 0.84 to 0.89 and the \src{UNRESOLVED} head 0.90 to 0.94, as high as on single-source prompts.
The \src{CONTEXT} head, however, drops from 0.59 to 0.69 on single-source prompts to 0.40 to 0.58 on two-source prompts, as the second source masks it.
Since each head outputs its own probability, a prompt with several sources can receive several high scores.

\clearpage
\section{Comparison at matched budgets}
\label{app:comparison}

We compared all methods on a stratified subset of 1,000 \src{SOUL} prompts, 200 per class, with DeepSeek-V4-Flash as the auxiliary model.
\Cref{tab:comparison} reports the F1 across the five classes, and bold marks the best value within each concept.
The \emph{posterior multiple runs} block extends our approach to multiple generations: each dLLM answers every prompt ten times at temperature $T = 0.5$, and the signals are averaged over the first one to ten draws.
Clarification ensembling after \citet{hou2024decomposing} answers clarified versions of each prompt, about 7.3 generations per prompt, with two auxiliary calls, and multi-response interpretation after \citet{nan2025multiple} gives one auxiliary call the prompt together with one to ten answers.
The rows without $\dagger$ are cross-validated within the subset by logistic regression.
The signals of \citet{vazhentsev2026uncertainty} are their trajectory signals, their AD family and, where defined, MCNLL; adding them to ours gains at most 0.04.

\begin{table}[h]
\centering\footnotesize
\setlength{\tabcolsep}{3.5pt}
\caption{\textbf{Comparison at matched budgets.}
Five class macro F1 on a stratified subset of 1,000 \src{SOUL} prompts, with DeepSeek-V4-Flash as the auxiliary model.
Bold marks the best value within each concept.
$^\dagger$~trained on the 15,108 \src{SOUL} prompts outside the subset. Other rows are cross-validated within the subset.}
\label{tab:comparison}
\begin{tabular}{@{}llcccccc@{}}
\toprule
Concept & Method & Generations & LLM calls & DGemma & Dream & Nemotron & LLaDA2.1 \\
\midrule
\multirow{4}{*}{\shortstack[l]{posterior\\only}} & \citeauthor{vazhentsev2026uncertainty} & 1 & 0 & 0.46 & 0.32 & 0.42 & 0.36 \\
 & Ours (signals) & 1 & 0 & 0.46 & 0.33 & 0.46 & 0.37 \\
 & Ours (signals + curves)$^\dagger$ & 1 & 0 & 0.51 & 0.42 & 0.50 & 0.47 \\
 & Ours (conv.\ probe)$^\dagger$ & 1 & 0 & \textbf{0.56} & \textbf{0.43} & \textbf{0.53} & \textbf{0.49} \\
\midrule
\multirow{6}{*}{\shortstack[l]{posterior\\multiple runs}} & \citeauthor{vazhentsev2026uncertainty} & 3 & 0 & 0.48 & 0.32 & 0.48 & 0.39 \\
 & \citeauthor{vazhentsev2026uncertainty} & 5 & 0 & 0.47 & 0.36 & 0.48 & 0.38 \\
 & \citeauthor{vazhentsev2026uncertainty} & 10 & 0 & 0.48 & 0.39 & 0.50 & 0.40 \\
 & Ours (signals) & 3 & 0 & 0.48 & 0.38 & 0.48 & \textbf{0.44} \\
 & Ours (signals) & 5 & 0 & 0.50 & 0.39 & 0.50 & \textbf{0.44} \\
 & Ours (signals) & 10 & 0 & \textbf{0.52} & \textbf{0.43} & \textbf{0.51} & \textbf{0.44} \\
\midrule
\multirow{6}{*}{\shortstack[l]{auxiliary\\LLMs}} & \citeauthor{hou2024decomposing} & $\approx$7.3 & 2 & 0.34 & 0.34 & 0.34 & 0.33 \\
 & \citeauthor{nan2025multiple} & 1 & 1 & 0.80 & \textbf{0.83} & 0.78 & 0.79 \\
 & \citeauthor{nan2025multiple} & 3 & 1 & 0.76 & 0.81 & 0.77 & 0.78 \\
 & \citeauthor{nan2025multiple} & 5 & 1 & 0.75 & 0.81 & 0.76 & 0.77 \\
 & \citeauthor{nan2025multiple} & 10 & 1 & 0.75 & 0.81 & 0.77 & 0.76 \\
 & Ours (prompt only) & 0 & 1 & \textbf{0.82} & 0.82 & \textbf{0.82} & \textbf{0.82} \\
\bottomrule
\end{tabular}
\end{table}

Our signals reveal the source of uncertainty from a single generation.
Trained on all prompts outside the stratified subset, the convolutional probe exceeds our signals with curves by at most 0.05 F1.
The wider probes of \Cref{tab:probe-capacity} stay within the same margin.
Additionally, our signals match or exceed those of \citet{vazhentsev2026uncertainty} at every budget.
To instruct the auxiliary models which labels to assign, we give them our labeling conventions (\Cref{app:questionnaire}) as context.
They therefore follow nearly the same process that produced the labels, and the prompt-only LLM performs best and marks an upper reference.
\citet{nan2025multiple} perform best with a single generation and do not improve with more responses.
\citet{hou2024decomposing} stay below our single generation on three of four models despite about seven times the compute.
Our method instead asks whether the computation of the model itself reveals the source, and trajectory signals read this computation at no cost beyond the generation.

We also recorded the subset with temperature sampling at $T = 0.5$.
One sampled generation yields almost the same F1 as a greedy one, and averaging the draws adds 0.05 to 0.10.
The signals therefore do not depend on greedy commit dynamics.
\end{revblock}


\begin{thebibliography}{37}
\providecommand{\natexlab}[1]{#1}
\providecommand{\url}[1]{\texttt{#1}}
\expandafter\ifx\csname urlstyle\endcsname\relax
  \providecommand{\doi}[1]{doi: #1}\else
  \providecommand{\doi}{doi: \begingroup \urlstyle{rm}\Url}\fi

\bibitem[Amayuelas et~al.(2024)Amayuelas, Wong, Pan, Chen, and
  Wang]{amayuelas2024knowledge}
Alfonso Amayuelas, Kyle Wong, Liangming Pan, Wenhu Chen, and William~Yang Wang.
\newblock Knowledge of knowledge: Exploring known-unknowns uncertainty with
  large language models.
\newblock In \emph{Association for Computational Linguistics}, 2024.

\bibitem[Austin et~al.(2021)Austin, Johnson, Ho, Tarlow, and van~den
  Berg]{austin2021structured}
Jacob Austin, Daniel~D. Johnson, Jonathan Ho, Daniel Tarlow, and Rianne van~den
  Berg.
\newblock Structured denoising diffusion models in discrete state-spaces.
\newblock In \emph{Advances in Neural Information Processing Systems}, 2021.

\bibitem[Chang et~al.(2026)Chang, Yu, Wang, Chen, Yu, Torr, and
  Gu]{chang2025tracedet}
Shenxu Chang, Junchi Yu, Weixing Wang, Yongqiang Chen, Jialin Yu, Philip Torr,
  and Jindong Gu.
\newblock {TraceDet}: Hallucination detection from the decoding trace of
  diffusion large language models.
\newblock In \emph{International Conference on Learning Representations}, 2026.

\bibitem[Chen et~al.(2025)Chen, Jiang, Sun, and Lin]{chen2025denoising}
Ziyu Chen, Xinbei Jiang, Peng Sun, and Tao Lin.
\newblock Optimizing decoding paths in masked diffusion models by quantifying
  uncertainty.
\newblock \emph{arXiv}, 2025.

\bibitem[Depeweg et~al.(2018)Depeweg, Hernandez-Lobato, Doshi-Velez, and
  Udluft]{depeweg2018decomposition}
Stefan Depeweg, Jose~Miguel Hernandez-Lobato, Finale Doshi-Velez, and Steffen
  Udluft.
\newblock Decomposition of uncertainty in {Bayesian} deep learning for
  efficient and risk-sensitive learning.
\newblock In \emph{Proceedings of the 35th International Conference on Machine
  Learning}. PMLR, 2018.

\bibitem[{Der Kiureghian} \& Ditlevsen(2009){Der Kiureghian} and
  Ditlevsen]{derkiureghian2009aleatory}
Armen {Der Kiureghian} and Ove Ditlevsen.
\newblock Aleatory or epistemic? {D}oes it matter?
\newblock \emph{Structural Safety}, 2009.

\bibitem[Farquhar et~al.(2024)Farquhar, Kossen, Kuhn, and
  Gal]{farquhar2024detecting}
Sebastian Farquhar, Jannik Kossen, Lorenz Kuhn, and Yarin Gal.
\newblock Detecting hallucinations in large language models using semantic
  entropy.
\newblock \emph{Nature}, 2024.

\bibitem[Gruber et~al.(2026)Gruber, Schenk, Schierholz, Kreuter, and
  Kauermann]{gruber2026sources}
Cornelia Gruber, Patrick~Oliver Schenk, Malte Schierholz, Frauke Kreuter, and
  G{\"o}ran Kauermann.
\newblock Sources of uncertainty in supervised machine learning---a
  statisticians' view.
\newblock \emph{Statistical Science}, 2026.

\bibitem[Hemmat et~al.(2026)Hemmat, Torr, Chen, and Yu]{hemmat2026tdgnet}
Arshia Hemmat, Philip Torr, Yongqiang Chen, and Junchi Yu.
\newblock {TDGNet}: Hallucination detection in diffusion language models via
  temporal dynamic graphs.
\newblock \emph{arXiv}, 2026.

\bibitem[Holderrieth \& Erives(2026)Holderrieth and
  Erives]{holderrieth2026introductionflowmatchingdiffusion}
Peter Holderrieth and Ezra Erives.
\newblock An introduction to flow matching and diffusion models.
\newblock \emph{arXiv}, 2026.

\bibitem[Hou et~al.(2024)Hou, Liu, Qian, Andreas, Chang, and
  Zhang]{hou2024decomposing}
Bairu Hou, Yujian Liu, Kaizhi Qian, Jacob Andreas, Shiyu Chang, and Yang Zhang.
\newblock Decomposing uncertainty for large language models through input
  clarification ensembling.
\newblock In \emph{Proceedings of the 41st International Conference on Machine
  Learning}. PMLR, 2024.

\bibitem[H{\"u}llermeier \& Waegeman(2021)H{\"u}llermeier and
  Waegeman]{huellermeier2021aleatoric}
Eyke H{\"u}llermeier and Willem Waegeman.
\newblock Aleatoric and epistemic uncertainty in machine learning: An
  introduction to concepts and methods.
\newblock \emph{Machine Learning}, 2021.

\bibitem[Kandpal et~al.(2023)Kandpal, Deng, Roberts, Wallace, and
  Raffel]{kandpal2023large}
Nikhil Kandpal, Haikang Deng, Adam Roberts, Eric Wallace, and Colin Raffel.
\newblock Large language models struggle to learn long-tail knowledge.
\newblock In \emph{International Conference on Machine Learning (ICML)},
  Proceedings of Machine Learning Research, 2023.

\bibitem[Kirchhof et~al.(2025)Kirchhof, Kasneci, and
  Kasneci]{kirchhof2025uncertainty}
Michael Kirchhof, Gjergji Kasneci, and Enkelejda Kasneci.
\newblock Position: Uncertainty quantification needs reassessment for
  large-language model agents.
\newblock In \emph{Proceedings of the 42nd International Conference on Machine
  Learning}. PMLR, 2025.

\bibitem[Kuhn et~al.(2023)Kuhn, Gal, and Farquhar]{kuhn2023semantic}
Lorenz Kuhn, Yarin Gal, and Sebastian Farquhar.
\newblock Semantic uncertainty: Linguistic invariances for uncertainty
  estimation in natural language generation.
\newblock In \emph{International Conference on Learning Representations}, 2023.

\bibitem[Lahlou et~al.(2023)Lahlou, Jain, Nekoei, Butoi, Bertin, Rector-Brooks,
  Korablyov, and Bengio]{lahlou2021deup}
Salem Lahlou, Moksh Jain, Hadi Nekoei, Victor~Ion Butoi, Paul Bertin, Jarrid
  Rector-Brooks, Maksym Korablyov, and Yoshua Bengio.
\newblock {DEUP}: Direct epistemic uncertainty prediction.
\newblock \emph{Transactions on Machine Learning Research}, 2023.

\bibitem[Lee et~al.(2023)Lee, Kim, Lee, Lee, Park, Lee, and
  Jung]{lee2023asking}
Dongryeol Lee, Segwang Kim, Minwoo Lee, Hwanhee Lee, Joonsuk Park, Sang-Woo
  Lee, and Kyomin Jung.
\newblock Asking clarification questions to handle ambiguity in open-domain
  {QA}.
\newblock In \emph{Findings of the Association for Computational Linguistics:
  EMNLP 2023}. Association for Computational Linguistics, 2023.

\bibitem[Li et~al.(2023)Li, Cheng, Zhao, Nie, and Wen]{li2023halueval}
Junyi Li, Xiaoxue Cheng, Xin Zhao, Jian-Yun Nie, and Ji-Rong Wen.
\newblock {H}alu{E}val: A large-scale hallucination evaluation benchmark for
  large language models.
\newblock In \emph{Conference on Empirical Methods in Natural Language
  Processing}, 2023.

\bibitem[Liu et~al.(2024)Liu, Min, Zettlemoyer, Choi, and
  Hajishirzi]{liu2025infinigramscalingunboundedngram}
Jiacheng Liu, Sewon Min, Luke Zettlemoyer, Yejin Choi, and Hannaneh Hajishirzi.
\newblock Infini-gram: Scaling unbounded n-gram language models to a trillion
  tokens.
\newblock In \emph{Conference on Language Modeling}, 2024.

\bibitem[Lu(2026)]{lu2026temporal}
Harry Lu.
\newblock Measuring temporal linguistic emergence in diffusion language models.
\newblock \emph{arXiv}, 2026.

\bibitem[Mallen et~al.(2023)Mallen, Asai, Zhong, Das, Khashabi, and
  Hajishirzi]{mallen2023popqa}
Alex Mallen, Akari Asai, Victor Zhong, Rajarshi Das, Daniel Khashabi, and
  Hannaneh Hajishirzi.
\newblock When not to trust language models: Investigating effectiveness of
  parametric and non-parametric memories.
\newblock In \emph{Proceedings of the Association for Computational
  Linguistics}, 2023.

\bibitem[Min et~al.(2020)Min, Michael, Hajishirzi, and
  Zettlemoyer]{min2020ambigqa}
Sewon Min, Julian Michael, Hannaneh Hajishirzi, and Luke Zettlemoyer.
\newblock {A}mbig{QA}: Answering ambiguous open-domain questions.
\newblock In \emph{Proceedings of the 2020 Conference on Empirical Methods in
  Natural Language Processing (EMNLP)}. Association for Computational
  Linguistics, 2020.

\bibitem[Nan et~al.(2025)Nan, He, Tandon, and Xu]{nan2025multiple}
Yang Nan, Pengfei He, Ravi Tandon, and Han Xu.
\newblock Can multiple responses from an {LLM} reveal the sources of its
  uncertainty?
\newblock In \emph{Findings of the Association for Computational Linguistics:
  EMNLP 2025}. Association for Computational Linguistics, 2025.

\bibitem[Ni et~al.(2026)Ni, Wang, Yue, Yu, Zhao, Hua, Chen, Song, Yu, Zheng,
  and Huang]{ni2026flexibility}
Zanlin Ni, Shenzhi Wang, Yang Yue, Tianyu Yu, Weilin Zhao, Yeguo Hua, Tianyi
  Chen, Jun Song, Cheng Yu, Bo~Zheng, and Gao Huang.
\newblock The flexibility trap: Rethinking the value of arbitrary order in
  diffusion language models.
\newblock In \emph{Proceedings of the 43rd International Conference on Machine
  Learning}. PMLR, 2026.

\bibitem[Nie et~al.(2025)Nie, Zhu, You, Zhang, Ou, Hu, Zhou, Lin, Wen, and
  Li]{nie2025large}
Shen Nie, Fengqi Zhu, Zebin You, Xiaolu Zhang, Jingyang Ou, Jun Hu, Jun Zhou,
  Yankai Lin, Ji-Rong Wen, and Chongxuan Li.
\newblock Large language diffusion models.
\newblock In \emph{Advances in Neural Information Processing Systems}, 2025.

\bibitem[Qian et~al.(2026)Qian, Tan, Liu, Yu, and Pan]{qian2026dynhd}
Yanyu Qian, Yue Tan, Yixin Liu, Wang Yu, and Shirui Pan.
\newblock {DynHD}: Hallucination detection for diffusion large language models
  via denoising dynamics deviation learning.
\newblock \emph{arXiv}, 2026.

\bibitem[Schweighofer et~al.(2025)Schweighofer, Aichberger, Ielanskyi, and
  Hochreiter]{schweighofer2024information}
Kajetan Schweighofer, Lukas Aichberger, Mykyta Ielanskyi, and Sepp Hochreiter.
\newblock On information-theoretic measures of predictive uncertainty.
\newblock In \emph{Proceedings of the 41st Conference on Uncertainty in
  Artificial Intelligence (UAI)}, Proceedings of Machine Learning Research,
  2025.

\bibitem[Shorinwa et~al.(2025)Shorinwa, Mei, Lidard, Ren, and
  Majumdar]{shorinwa2025survey}
Ola Shorinwa, Zhiting Mei, Justin Lidard, Allen~Z. Ren, and Anirudha Majumdar.
\newblock A survey on uncertainty quantification of large language models:
  Taxonomy, open research challenges, and future directions.
\newblock \emph{ACM Computing Surveys}, 2025.

\bibitem[Soldaini et~al.(2024)Soldaini, Kinney, Bhagia, Schwenk, Atkinson,
  Authur, Bogin, Chandu, Dumas, Elazar, Hofmann, Jha, Kumar, Lucy, Lyu,
  Lambert, Magnusson, Morrison, Muennighoff, Naik, Nam, Peters, Ravichander,
  Richardson, Shen, Strubell, Subramani, Tafjord, Walsh, Zettlemoyer, Smith,
  Hajishirzi, Beltagy, Groeneveld, Dodge, and
  Lo]{soldaini2024dolmaopencorpustrillion}
Luca Soldaini, Rodney Kinney, Akshita Bhagia, Dustin Schwenk, David Atkinson,
  Russell Authur, Ben Bogin, Khyathi Chandu, Jennifer Dumas, Yanai Elazar,
  Valentin Hofmann, Ananya~Harsh Jha, Sachin Kumar, Li~Lucy, Xinxi Lyu, Nathan
  Lambert, Ian Magnusson, Jacob Morrison, Niklas Muennighoff, Aakanksha Naik,
  Crystal Nam, Matthew~E. Peters, Abhilasha Ravichander, Kyle Richardson,
  Zejiang Shen, Emma Strubell, Nishant Subramani, Oyvind Tafjord, Pete Walsh,
  Luke Zettlemoyer, Noah~A. Smith, Hannaneh Hajishirzi, Iz~Beltagy, Dirk
  Groeneveld, Jesse Dodge, and Kyle Lo.
\newblock Dolma: an open corpus of three trillion tokens for language model
  pretraining research.
\newblock In \emph{Proceedings of the 62nd Annual Meeting of the Association
  for Computational Linguistics}, 2024.

\bibitem[Tomov et~al.(2025)Tomov, Fuchsgruber, Wollschl{\"a}ger, and
  G{\"u}nnemann]{tomov2025entropy}
Tim Tomov, Dominik Fuchsgruber, Tom Wollschl{\"a}ger, and Stephan
  G{\"u}nnemann.
\newblock Entropy is not enough: Uncertainty quantification for {LLMs} fails
  under aleatoric uncertainty.
\newblock In \emph{NeurIPS 2025 Workshop on SPIGM}, 2025.

\bibitem[Vazhentsev et~al.(2026)Vazhentsev, Smirnov, Li, Panov, Baldwin, and
  Shelmanov]{vazhentsev2026uncertainty}
Artem Vazhentsev, Vladislav Smirnov, David Li, Maxim Panov, Timothy Baldwin,
  and Artem Shelmanov.
\newblock Uncertainty quantification for large language diffusion models.
\newblock \emph{arXiv}, 2026.

\bibitem[Wei et~al.(2024)Wei, Karina, Chung, Jiao, Papay, Glaese, Schulman, and
  Fedus]{wei2024simpleqa}
Jason Wei, Nguyen Karina, Hyung~Won Chung, Yunxin~Joy Jiao, Spencer Papay,
  Amelia Glaese, John Schulman, and William Fedus.
\newblock Measuring short-form factuality in large language models.
\newblock \emph{arXiv:2411.04368}, 2024.

\bibitem[Wu et~al.(2026)Wu, Zhang, Xue, Liu, Diao, Zhu, Luo, Han, and
  Xie]{wu2025fastdllm}
Chengyue Wu, Hao Zhang, Shuchen Xue, Zhijian Liu, Shizhe Diao, Ligeng Zhu, Ping
  Luo, Song Han, and Enze Xie.
\newblock {Fast-dLLM}: Training-free acceleration of diffusion {LLM} by
  enabling {KV} cache and parallel decoding.
\newblock In \emph{International Conference on Learning Representations}, 2026.

\bibitem[Ye et~al.(2025)Ye, Xie, Zheng, Gao, Wu, Jiang, Li, and
  Kong]{ye2025dream}
Jiacheng Ye, Zhihui Xie, Lin Zheng, Jiahui Gao, Zirui Wu, Xin Jiang, Zhenguo
  Li, and Lingpeng Kong.
\newblock {Dream 7B}: Diffusion large language models.
\newblock \emph{arXiv}, 2025.

\bibitem[Zhang et~al.(2024)Zhang, Qin, Deng, Huang, Lei, Liu, Jin, Liang, and
  Chua]{zhang2024clamber}
Tong Zhang, Peixin Qin, Yang Deng, Chen Huang, Wenqiang Lei, Junhong Liu,
  Dingnan Jin, Hongru Liang, and Tat-Seng Chua.
\newblock {CLAMBER}: A benchmark of identifying and clarifying ambiguous
  information needs in large language models.
\newblock In \emph{Proceedings of the 62nd Annual Meeting of the Association
  for Computational Linguistics}, 2024.

\bibitem[Zhang et~al.(2026)Zhang, Wang, Tan, He, Qian, Liu, Chang, Pan, and
  Wang]{zhang2026demts}
Xin Zhang, Yili Wang, Yue Tan, Xin He, Yanyu Qian, Yixin Liu, Yi~Chang, Shirui
  Pan, and Xin Wang.
\newblock {DeMTS}: Denoising trajectories as multivariate time series for
  hallucination detection in diffusion language models.
\newblock \emph{arXiv}, 2026.

\bibitem[Zhao et~al.(2024)Zhao, Ren, Hessel, Cardie, Choi, and
  Deng]{zhao2024wildchat}
Wenting Zhao, Xiang Ren, Jack Hessel, Claire Cardie, Yejin Choi, and Yuntian
  Deng.
\newblock {WildChat}: {1M} {ChatGPT} interaction logs in the wild.
\newblock In \emph{The Twelfth International Conference on Learning
  Representations}, 2024.

\end{thebibliography}
\end{document}